# A Reproducible Multi-Camera Framework for Synchronized Video Acquisition, Calibration, 3D Human Pose Reconstruction, and Markerless Gait Analysis

**Sergio Mejia-Romero**[1]*; **Joseph Paul Nemargut**[1,2]

[1] *School of Optometry, University of Montreal, 3744 rue Jean Brillant, Montreal, QC, H3T 1P1, Canada*

[2] *Centre de Recherche Interdisciplinaire en Réadaptation du Montréal métropolitain, Montréal, QC, Canada*

** Corresponding author: Sergio Mejia-Romero*

## Abstract

**Background**

Quantitative gait analysis provides objective measures of human locomotion that are useful in biomechanics, rehabilitation, mobility assessment, and movement research. Temporal correspondence, camera calibration, cross-view keypoint association, triangulation, and downstream gait measurement can each introduce error, yet these stages are often evaluated separately or treated as hidden processing steps. Conventional three-dimensional motion-capture systems provide accurate measurements but require specialized laboratory infrastructure, calibrated capture volumes, reflective markers, and dedicated hardware. We developed a markerless system that combines synchronized video, camera calibration, multi-view pose estimation, triangulation, and gait analysis in a single acquisition and processing workflow.

**Objective**

We developed and evaluated a reproducible multi-camera system that treats synchronized video acquisition, geometric camera calibration, markerless two-dimensional pose estimation, metric three-dimensional reconstruction, and extraction of quantitative gait parameters. The current implementation uses two cameras and was designed so that additional viewpoints and inertial measurements can be incorporated without changing the basic acquisition workflow.

**Methods**

We recorded the same walking volume simultaneously with two USB cameras. We calibrated each camera to estimate intrinsic parameters and lens distortion using a ChArUco target, then estimated the relative camera geometry for multi-view reconstruction. Anatomical keypoints were detected independently in each view and paired across synchronized frames. Corresponding 2D observations were triangulated to obtain 3D joint coordinates. Confidence values, reprojection checks, outlier rejection, and temporal processing were retained as separate steps so that errors could be traced through the pipeline.

**Validation**

We evaluated the system at the camera-calibration, temporal-synchronization, geometric-reconstruction, human-pose-reconstruction, and gait-analysis levels. Calibration performance was quantified from reprojection residuals, temporal correspondence from recorded frame timestamps, and geometric reconstruction from the corridor-global calibration. A measured staircase provided an additional physical reference for vertical reconstruction. Level walking was used to demonstrate continuous 3D human-pose reconstruction and extraction of preliminary spatiotemporal gait variables.

**Conclusion**

The principal contribution is a reproducible and traceable measurement chain that connects synchronized multi-camera acquisition to markerless 3D locomotion analysis while preserving the intermediate information needed to identify where error enters the pipeline. The resulting workflow connects synchronized acquisition directly to markerless 3D gait analysis while preserving the intermediate data required to identify calibration, synchronization, pose-estimation, and reconstruction errors. Rather than proposing a new calibration or pose-estimation algorithm, the framework integrates established components into a session-based system that can be reprocessed, audited, and extended to additional cameras and inertial sensors, also use in an more complex locomotor tasks.

## 1. Introduction

Human gait depends on coordinated musculoskeletal, sensory, and neural function. Quantitative gait measures such as walking velocity, cadence, step and stride characteristics, temporal symmetry, and joint kinematics are commonly used to describe locomotor performance and to detect changes that may not be evident from visual observation alone [1–4].

Three-dimensional gait analysis is commonly performed with marker-based optical motion-capture systems. These systems provide accurate marker trajectories in a calibrated volume, but they require specialized equipment, controlled acquisition conditions, and placement of physical markers on the participant. Marker preparation increases acquisition time and can introduce variability related to landmark placement and soft-tissue motion [5]. These requirements also limit the use of laboratory motion capture for repeated measurements in larger or less controlled environments.

Markerless pose estimation reduces this preparation burden by detecting anatomical landmarks directly from video. Deep-learning methods have substantially improved 2D keypoint detection [7,8], but a monocular image does not directly provide metric depth. Occlusion, viewpoint, illumination, clothing, motion blur, and ambiguity in body configuration can therefore affect the estimated pose.

We use a multi-view approach in which the same movement is recorded from different viewpoints. Once intrinsic and extrinsic camera parameters are known, corresponding 2D keypoints can be combined geometrically to estimate 3D anatomical positions [5,6,10,15].

The accuracy of the final gait variables depends on more than the pose-estimation model. Calibration error, temporal misalignment, incorrect keypoint localization, cross-view correspondence, and triangulation error can all propagate to the reconstructed trajectory. We therefore treat acquisition, calibration, synchronization, pose estimation, and reconstruction as separate measurement stages.

For this reason, we report the camera configuration, capture settings, ChArUco geometry, synchronization procedure, confidence criteria, coordinate transformations, and reconstruction steps. The goal is to make the complete acquisition-to-analysis procedure reproducible rather than reporting only the final 3D skeleton.

In this study, we developed and tested a two-camera markerless system for human walking. The system records synchronized video, calibrates the cameras, estimates 2D body keypoints, reconstructs 3D joint trajectories, and derives gait measures. The two-camera implementation is the first configuration of a system designed to support additional cameras and sensing modalities.

Recent open-source calibration frameworks illustrate how camera calibration can itself be treated as a specialized optimization problem, including joint bundle adjustment across multiple cameras and targets and richer diagnostics such as parameter uncertainty, spatial residual structure, image coverage, and held-out error [17]. The present study addresses a complementary system-level problem: integrating calibrated multi-view acquisition with synchronized human pose reconstruction and gait-oriented analysis while retaining intermediate measurements for error tracing.

The specific contributions of this study are:

- An end-to-end, reproducible workflow linking synchronized multi-camera acquisition to markerless three-dimensional locomotion analysis.
- A session-based data architecture that preserves raw videos, timestamps, calibration products, reconstruction outputs, and analysis results so that later processing can be repeated without reacquiring the trial.
- A modular reconstruction pipeline connecting two-dimensional human pose estimation with confidence-aware multi-view triangulation, reprojection-based quality control, and temporal processing.
- A procedure for transforming metric three-dimensional anatomical trajectories into quantitative spatiotemporal gait measurements while retaining the underlying intermediate data.
- A stage-wise validation strategy that separates calibration, synchronization, geometric reconstruction, human-pose reconstruction, and gait-analysis evidence instead of collapsing performance into a single final metric.
- An extensible architecture in which the present two-camera implementation serves as a practical starting point for additional calibrated views, inertial measurements, stairs, outdoor environments, and more complex locomotor tasks.

We therefore evaluate the system as a measurement chain from camera acquisition to the final description of gait. The contribution lies in the integration, traceability, and stage-specific evaluation of this chain rather than in claiming novelty for the established calibration or pose-estimation algorithms used within it.

## 2. System Architecture

### 2.1 Framework Overview

We implemented the processing sequence as seven stages [10]:

- Synchronized multi-camera video acquisition
- Camera calibration
- 2D human pose estimation
- Cross-view keypoint association
- 3D triangulation
- Temporal processing
- Quantitative gait analysis

The stages are separated in software so that a pose model or filtering method can be changed without repeating camera calibration or acquisition. This was useful during development because the same recordings could be reprocessed after changes to the pose or reconstruction code.

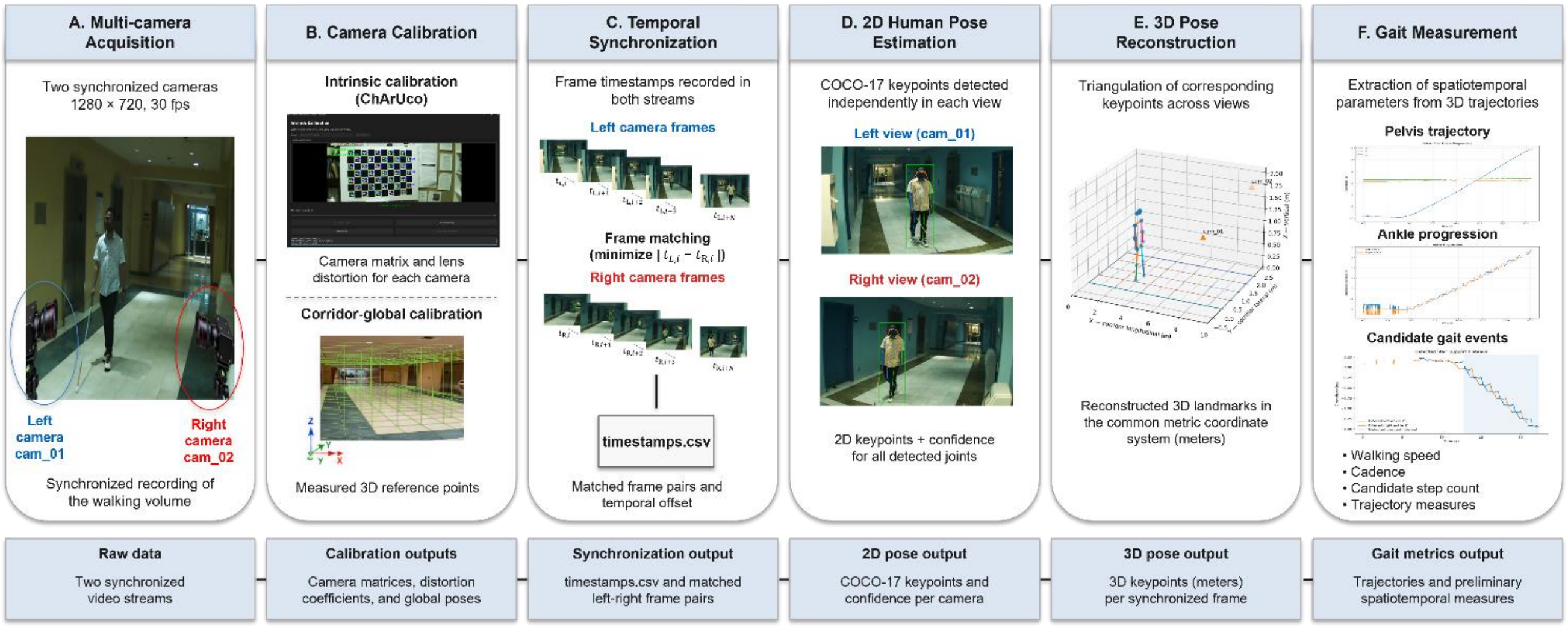

Figure 1. Acquisition and processing sequence used in the multi-camera markerless gait-analysis system.

During recording, both cameras observe the same walking volume. Calibration maps image coordinates to a common 3D coordinate system. The pose model then provides 2D anatomical landmarks for each camera, and corresponding landmarks are triangulated to reconstruct the 3D skeleton.

We retain the keypoint confidence and reprojection information with the reconstructed trajectory. Low-confidence detections and implausible positions can then be excluded before temporal processing and gait analysis.

## 2.2 Hardware Configuration

We used two Arducam 12-MP USB cameras based on the Sony IMX477 sensor, each fitted with a 2.8–12 mm CS-mount adjustable lens. The cameras were connected to a Microsoft Surface Pro 10 running Windows and were recorded through the custom AI Scene CAMM Capture application.

Recordings were performed in an indoor corridor approximately 10 m long and 5.24 m wide. The cameras were positioned at opposing viewpoints to maintain an overlapping view of the participant while providing angular separation for triangulation.

In the level-walking configuration, the two cameras were installed at opposing viewpoints so that the participant remained within an overlapping observation volume while walking through the corridor. Camera placement was defined from the corridor-global calibration rather than inferred from nominal room dimensions. The level-walking calibration produced an inter-camera baseline of 3.058 m, with the reconstructed camera centers expressed in the common metric corridor coordinate system.

The current study uses two cameras. The software and calibration data structures, however, use camera identifiers and roles rather than a fixed two-camera assumption, allowing additional calibrated views to be added later.

| Component | Specification |
| --- | --- |
| Camera | Arducam USB camera (2 units) |
| Image sensor | Sony IMX477, 12 MP |
| Sensor resolution | 12 MP sensor; acquisition at 1280 × 720 px |
| Lens | 2.8–12 mm CS-mount adjustable lens |
| Number of cameras | 2 (cam_01/left and cam_02/right) |
| Acquisition computer | Microsoft Surface Pro 10, Windows |
| Experimental environment | Indoor corridor; stair descent used as proof of concept |
| Corridor dimensions | Approximately 10 m × 5.24 m |

| **Component** | **Specification** |
| --- | --- |
| Video resolution | 1280 × 720 px |
| Acquisition frame rate | 30 frames/s (nominal frame period 33.33 ms) |
| Exposure configuration | Automatic exposure (camera default); |
| Camera baseline | 3m |
| Camera height | 1.75m |
| Capture codec | MJPG |
| Camera access | OpenCV VideoCapture with Windows DirectShow backend |
| Camera identity | Persistent experimental roles stored independently of temporary Windows camera index |
| Capture application | AI Scene CAMM Capture; Python/PySide6/OpenCV |
| Session outputs | Left/right AVI video, timestamps.csv, session metadata, calibration and analysis links |
| Processing computer | Dedicated Ubuntu server; FastAPI-based backend |
| Intrinsic ChArUco board | 7 × 5 squares; 30 mm square length; 22 mm marker length; DICT_5X5_100 |
| Intrinsic calibration acquisition | Target 20 valid images; minimum 10; ≥6 markers and ≥8 ChArUco corners required |

Table 1. Hardware and acquisition specifications used in the current implementation.

## 2.3 Software Architecture

We developed AI Scene CAMM Capture as a Python desktop application for camera detection, hardware assignment, calibration, recording, and session management. Camera access and calibration use OpenCV, and the desktop interface uses PySide6. The acquisition configuration used 1280 × 720 video at 30 frames/s with MJPG encoding.

Each recording creates a session directory containing the left and right videos, a timestamp file, and the metadata required to link the acquisition to its calibration and analysis outputs. Raw videos are retained so that pose-estimation and reconstruction methods can be rerun without reacquiring the trial.

The Surface Pro is used for portable acquisition. Processing is separated from recording and can be executed on the dedicated Ubuntu server. The server-side project uses a FastAPI backend with separate components for sessions, calibration, reconstruction, analysis, models, recordings, and results.

In the implemented architecture, the Microsoft Surface Pro 10 serves as the portable Windows acquisition station, whereas computational processing is organized on a dedicated Ubuntu server. The server-side implementation uses a FastAPI-based backend and separates session management, calibration, reconstruction, analysis, recordings, calibration outputs, models, and results into distinct project components. This separation allows acquisition to continue independently from later 3D reconstruction and analysis while maintaining a session-level link between the original recordings and derived outputs.

| **Subsystem** | **Implemented configuration** |
| --- | --- |
| Desktop acquisition | Python; PySide6 graphical interface; OpenCV camera access/calibration |
| Camera API | OpenCV VideoCapture using CAP_DSHOW on Windows |
| Requested capture settings | 1280 × 720 px; 30 frames/s; MJPG |
| Camera detection | Indices 0–10 scanned; warm-up frames read; actual resolution/FPS/codec stored |
| Camera roles | cam_01 = left; cam_02 = right; role stored separately from OS index |
| Session storage | backend/sessions/session_<timestamp>/ with videos, timestamps, analysis outputs |
| Calibration storage | backend/calibrations/ with intrinsic and stereo JSON outputs |
| Server processing | Ubuntu; FastAPI-based backend; separate reconstruction/analysis components |

Table 2. Implemented acquisition and processing configuration.

### 2.4 Session and Data Management

Each recording creates a session-specific data structure containing the synchronized videos and the metadata required to reproduce subsequent processing. Calibration products and reconstruction outputs are stored separately from the raw recordings, while analysis results are linked back to the originating session. This design was adopted to preserve raw data, avoid overwriting calibration products, and permit reconstruction or gait-analysis algorithms to be rerun without reacquiring the original videos.

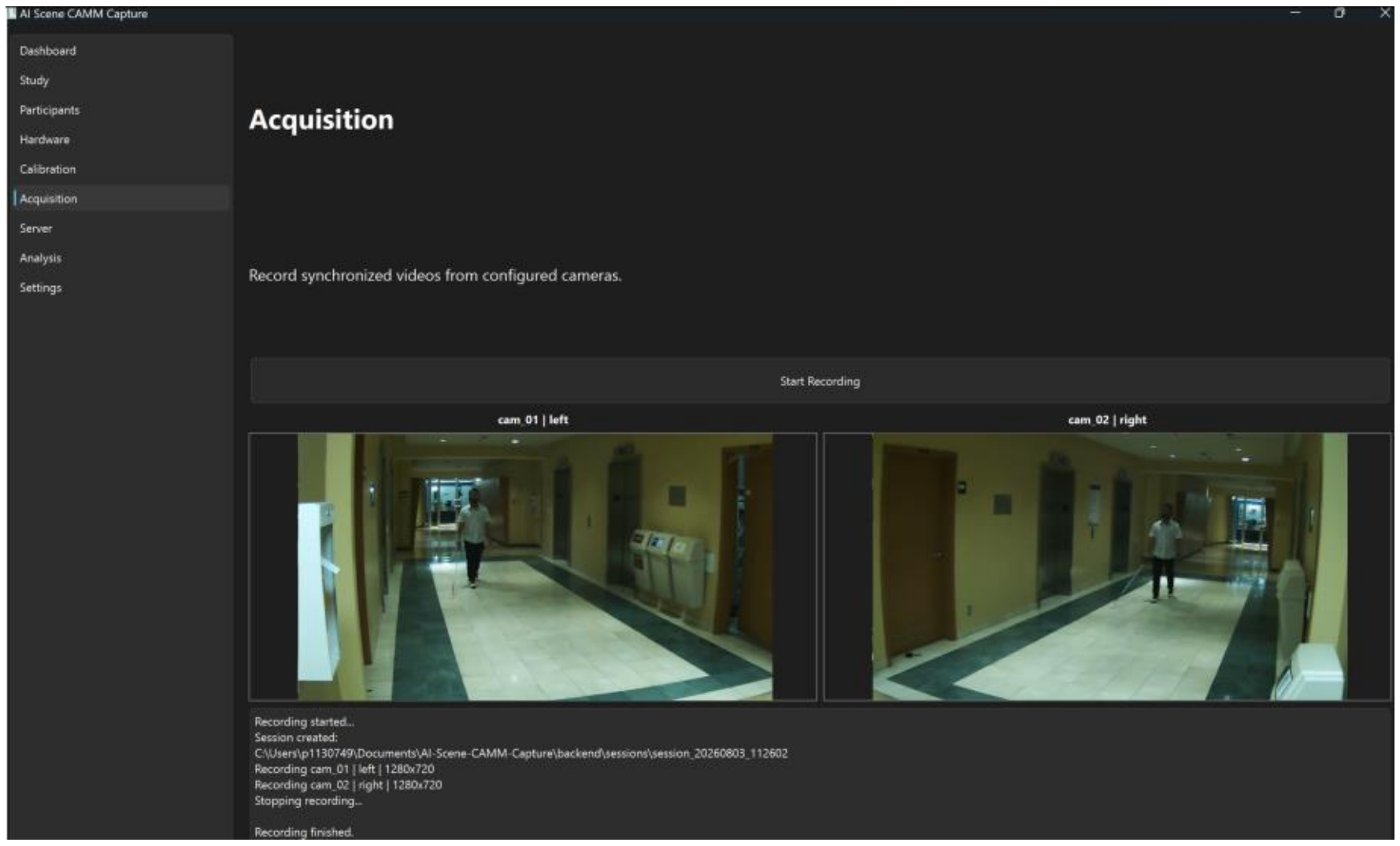

Figure 2. AI Scene CAMM Capture interface used for hardware detection, calibration, and synchronized recording.

## 3. Synchronized Multi-Camera Video Acquisition

### 3.1 Acquisition Procedure

At application startup, the software scans the available Windows camera indices with OpenCV/DirectShow, validates a usable frame, and records the detected resolution, frame rate, codec, and camera index. The selected devices are then assigned persistent experimental roles (cam_01/left and cam_02/right).

Windows camera indices changed after device reconnection during development (for example, the two cameras were observed at indices 2 and 3 in one configuration and at 0 and 3 after reconnection). We therefore treat the numerical index only as a temporary operating-system address and store the resolved physical-camera role with each session.

The recording worker opens both assigned cameras using the stored capture settings and records the two streams within the same session. A timestamp CSV is saved with the recordings so that inter-camera timing can be evaluated independently of nominal frame number.

For camera $c$, frame $i$ is represented as:

$$F_{c,i} = \{I_{c,i}, t_{c,i}\}$$

where $I(c,i)$ is the acquired image and $t(c,i)$ is its associated timestamp.

### 3.2 Temporal Synchronization

For three-dimensional reconstruction of dynamic movement, corresponding images should represent approximately the same physical instant. Temporal misalignment introduces spatial reconstruction errors that increase with movement velocity. [1,10]

For corresponding frames from cameras 1 and 2, temporal synchronization error is defined as:

$$\Delta t_i = \left| t_{1,i} - t_{2,j} \right|$$

where $j$ is the frame in the second stream temporally associated with frame $i$.

| Metric | Current value / status |
| --- | --- |
| Acquisition frame rate | 30 frames/s |
| Nominal frame period | 33.33 ms |
| Timestamp stream | timestamps.csv stored with each session |
| Mean inter-camera offset | 14.63 ms |

| **Metric** | **Current value / status** |
| --- | --- |
| Standard deviation | 1.88 ms |
| Median | 14.10 ms |
| 95th percentile | 18.14 ms |
| Maximum | 26.80 ms |

Table 3. Temporal synchronization performance measured from 784 timestamp-matched frame pairs in the level-walking recording.

# 4. Camera Calibration

## 4.1 Calibration Strategy

We calibrated the cameras in two steps. Intrinsic calibration was performed separately for each camera, followed by stereo/extrinsic calibration using paired ChArUco observations from both views [12,13]. These are established OpenCV-based calibration procedures; in the present framework, calibration is treated as one traceable measurement stage that supplies the metric geometry required for later human-pose reconstruction rather than as a new standalone calibration algorithm.

The calibration code uses an OpenCV ChArUco board with a 7 × 5 square layout, 30-mm square length, 22-mm marker length, and DICT_5X5_100 dictionary. The acquisition interface requires at least 20 valid images and was configured to collect 30 or more views while the board was translated and tilted across the image [12,13].

For corridor-scale calibration, rigid printed ChArUco targets were also prepared to improve target visibility at longer camera-to-target distances. All calibration values reported in this study were obtained from targets with known physical dimensions.

## 4.2 Intrinsic Camera Calibration

Intrinsic calibration estimates focal lengths, principal point, and lens-distortion coefficients for each camera [12]. The intrinsic matrix is written as:

$$K = \begin{bmatrix} f_x & 0 & c_x \\ 0 & f_y & c_y \\ 0 & 0 & 1 \end{bmatrix}$$

where $f_x$ and $f_y$ are the focal lengths in pixel units and $(c_x, c_y)$ is the principal point.

Lens distortion coefficients are estimated simultaneously. We acquired calibration views with the board at different translations, depths, and orientations and included observations near the image boundaries to constrain lens distortion. The software rejects captures that do not meet the minimum marker and ChArUco-corner requirements.

Intrinsic calibration is performed independently for the left and right cameras. The acquisition interface provides live ChArUco detection feedback while multiple valid observations are collected, ensuring that the target is represented at different image locations, distances, and orientations before the camera matrix and distortion coefficients are computed. This follows the principle that a planar calibration target should be observed under multiple poses to constrain the intrinsic model. [12,13]

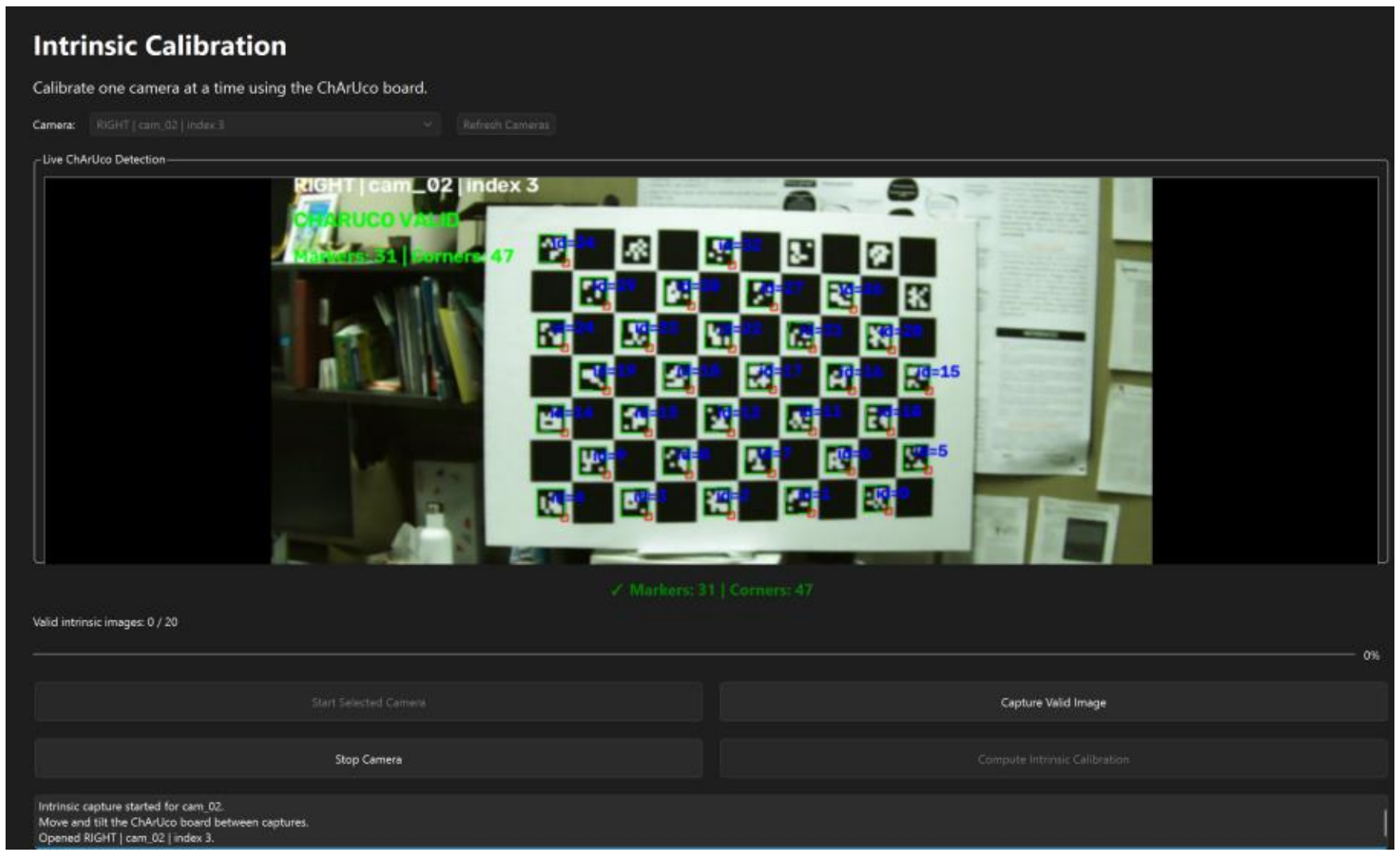

Figure 3. Intrinsic-calibration interface showing ChArUco detection and coverage of the camera field of view.

For each camera, we retained the calibration-board geometry, physical square and marker dimensions, ChArUco dictionary, image resolution, number of accepted calibration images, estimated intrinsic matrix, distortion coefficients, and reprojection-error measures.

## 4.3 Calibration Reprojection Error

We quantify intrinsic calibration quality using the difference between detected ChArUco image points and the same points reprojected with the estimated camera model. The mean point-wise reprojection error and the OpenCV calibration RMS are stored with each calibration.

$$E_{\text{reproj}} = \sqrt{\frac{1}{N}\sum_{i=1}^{N}\|p_i - \hat{p}_i\|^2}$$

where $p_i$ is the observed image position of calibration point $i$ and $\hat{p}_i$ is its predicted position according to the estimated camera model.

Per-image errors are retained to identify individual calibration observations that may disproportionately influence the estimated parameters.

## 4.4 Extrinsic Calibration

After intrinsic calibration, paired ChArUco images from the left and right views are used to estimate the relative rotation and translation between cameras. At least 20 valid stereo pairs are required by the current implementation.

For extrinsic calibration, the AI Scene CAMM Capture calibration interface displays both configured camera streams concurrently and evaluates ChArUco detections in the paired views (See Figure 4 ). Calibration observations are retained only when the target geometry required by the stereo solution is valid in the participating views. The resulting relative rotation and translation are saved with the calibration session and are subsequently used to construct the camera projection matrices. [10,15]

A three-dimensional point expressed relative to the first camera can be transformed into the coordinate system of the second camera using:

$$X_2 = RX_1 + t$$

where $R$ is the relative rotation matrix and t is the translation vector.

Together with the intrinsic camera parameters, these transformations define the projection matrices required for multi-view triangulation. [15]

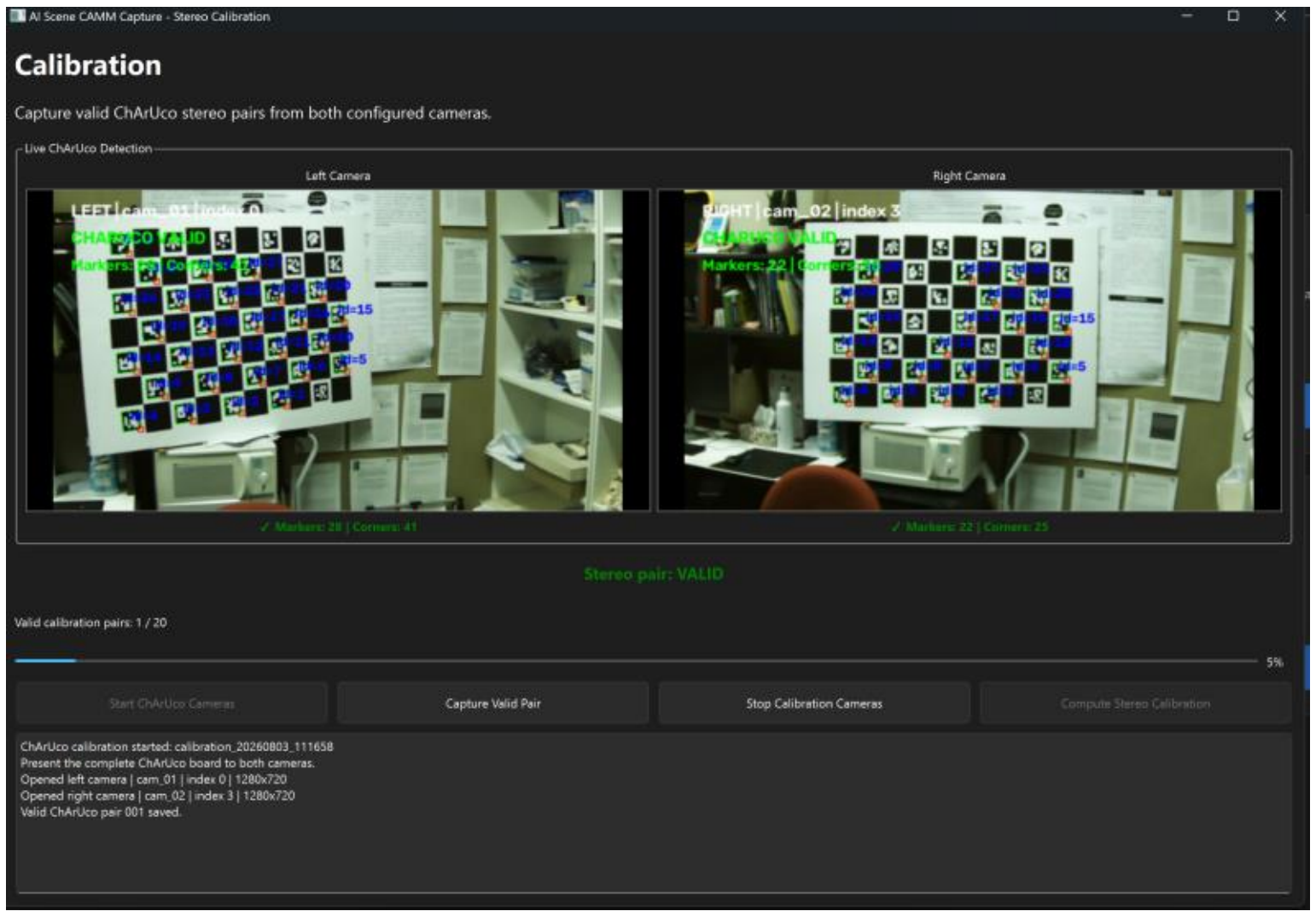

Figure 4. Stereo-calibration interface showing simultaneous ChArUco detection in the left and right camera views.

We additionally established a common corridor coordinate system so that reconstructed trajectories could be expressed in metric longitudinal, lateral, and vertical coordinates.

# 5. Markerless 2D Human Pose Estimation

For each synchronized frame, we estimate anatomical keypoints independently in the left and right videos. The current analysis pipeline stores the keypoint coordinates and confidence values for every frame and generates annotated videos for visual quality control.

For anatomical landmark ($k$), camera ($c$), and frame ($i$), the estimated observation is represented as:

$$p_{c,i,k} = (u, v, s)$$

where $u$ and $v$ are image coordinates and $s$ is the model confidence score.

Only observations satisfying a predefined confidence criterion are considered valid candidates for three-dimensional reconstruction. Confidence scores are retained rather than discarded so that subsequent processing stages can distinguish high-confidence from uncertain observations. [10,11]

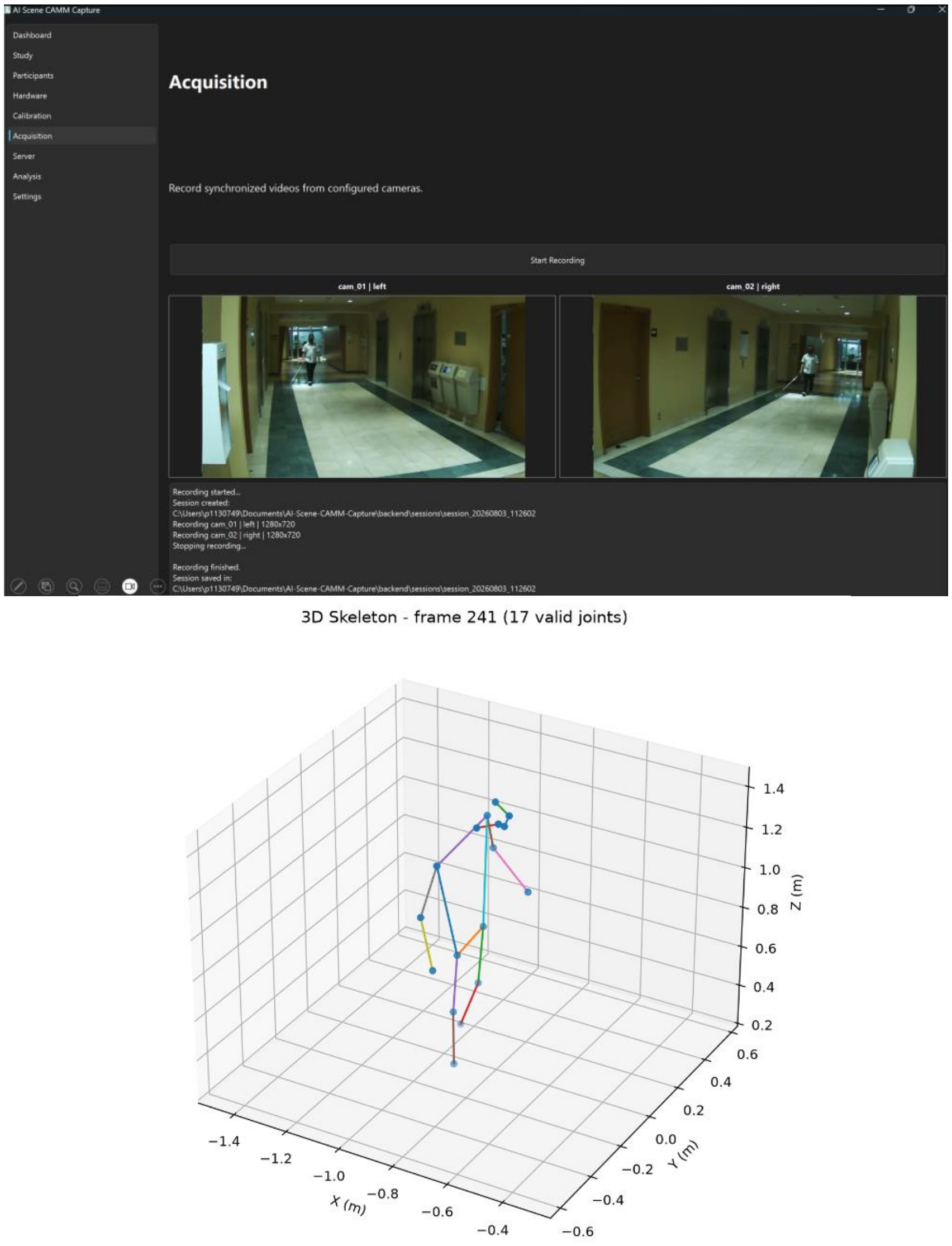

Figure 5. Temporally corresponding camera views and reconstructed pose output used for multi-view analysis.

The implemented pose-processing pipeline exported COCO-17 keypoints together with bounding-box confidence, per-keypoint confidence, frame index, timestamp, inference time, and camera role. These frame-level outputs were retained for the synchronized multi-view reconstruction and visual quality control.

The reconstruction architecture was implemented within the MMPose-compatible analysis workflow and was designed to remain pose-model agnostic. UniTransPose was evaluated during development as a 2D pose-estimation candidate because its joint-token and local-global attention architecture is intended for efficient human pose estimation [16]. The results reported here are based on the stored COCO-17 detections and reconstructed trajectories generated by the implemented processing pipeline.

# 6. Multi-View 3D Human Pose Reconstruction

## 6.1 Projection Model

For a calibrated camera, the projection of a homogeneous three-dimensional point ($X$) onto the image plane can be represented as: [15]

$$x \sim PX$$

where $P$ is the camera projection matrix constructed from the intrinsic and extrinsic parameters.

For two cameras observing the same anatomical landmark:

$$x_1 \sim P_1X$$

$$x_2 \sim P_2X$$

The three-dimensional position ($X$) can therefore be estimated from the corresponding two-dimensional observations through triangulation. [10,15]

## 6.2 Confidence-Aware Triangulation

We triangulate a joint only when the corresponding anatomical landmark is available in both views. The 3D point is then reprojected to the cameras and the reprojection residual is retained as a quality-control measure [10,15].

The reconstruction pipeline includes:

- Temporal frame correspondence;
- Anatomical keypoint correspondence;
- Confidence-based observation rejection;
- Geometric triangulation;
- Reprojection verification;
- Detection of implausible reconstructed positions;
- Temporal consistency evaluation.

The reconstruction implementation uses the previously estimated intrinsic and extrinsic parameters to form one projection matrix per camera. Corresponding 2D keypoints from synchronized frames are triangulated in metric 3D space, and the reconstructed point is reprojected into the source views as an internal quality-control step. This combination of calibration, triangulation, and reprojection checking follows established multi-view reconstruction practice. [10,15]

After triangulation, the reconstructed three-dimensional point is projected back into each camera. Large reprojection discrepancies indicate potentially incorrect two-dimensional detections or unstable triangulation. [10,15]

This permits reconstruction quality to be evaluated at the level of individual anatomical landmarks rather than accepting every triangulated point.

## 6.3 Three-Dimensional Skeleton Representation

For each time point, the reconstructed human pose is represented as a collection of three-dimensional anatomical landmarks:

$$S_t = \{X_{t,1}, X_{t,2}, \ldots, X_{t,K}\}$$

where $K$ is the number of anatomical landmarks reconstructed by the selected pose model.

The resulting sequence:

$$S = \{S_1, S_2, \ldots, S_T\}$$

describes the three-dimensional evolution of the body throughout the walking trial.

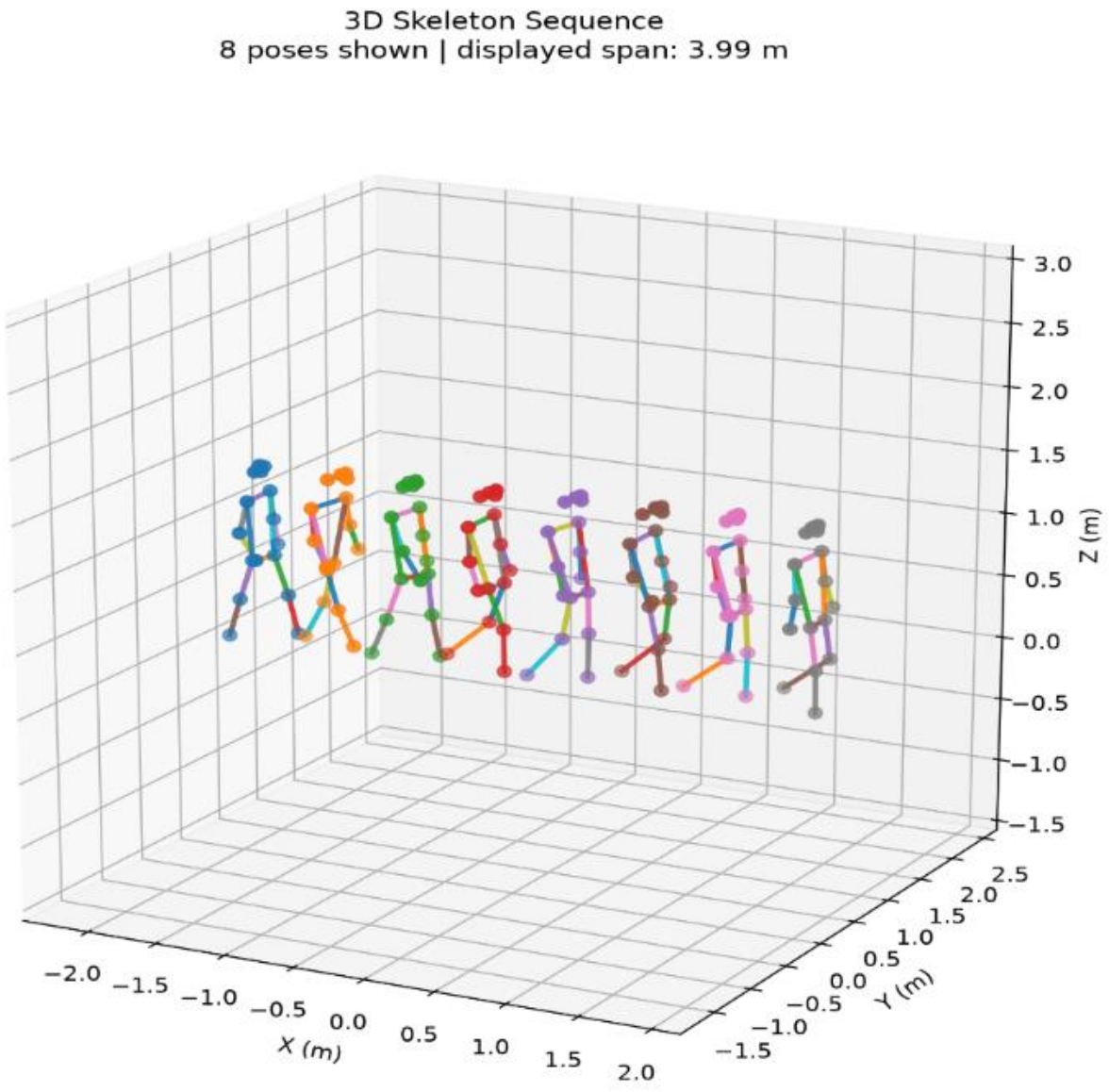

Figure 6. Example 3D skeleton sequence reconstructed from a recorded walking trial.

## 7. Temporal Processing and Trajectory Quality Control

The reconstructed trajectories can contain isolated outliers, short gaps, and high-frequency fluctuations when a landmark is occluded or detected with low confidence [9–11]. We therefore keep the raw reconstruction and the processed trajectory as separate outputs.

The processing pipeline therefore separates the original reconstructed trajectory from the processed trajectory. This distinction preserves the possibility of quantitatively evaluating the effect of filtering.

## 8. Quantitative Gait Analysis

We use the reconstructed 3D trajectories to derive gait variables including walking speed, cadence, step and stride length, step width, temporal gait measures, and lower-limb kinematics where the reconstructed landmarks are sufficiently stable [1–6,14].

### 8.1 Spatiotemporal Parameters

For the present analysis, we derived walking duration, progression displacement, three-dimensional path length, progression speed, lateral and vertical pelvis displacement, and preliminary temporal gait information from the reconstructed trajectories.

### 8.2 Gait Event Detection

Foot and Pelvis trajectories are analyzed to identify characteristic gait events including heel strike and toe-off. [1-6,14]

Detection is performed using three-dimensional foot position and velocity relative to the direction of progression. Identified events divide the continuous walking sequence into individual gait cycles.

Foot and pelvis trajectories were examined to identify alternating lower-limb progression and candidate gait events. Candidate events were detected from three-dimensional ankle progression relative to the estimated direction of walking. The resulting event sequence was used to calculate candidate step count, mean event interval, and cadence. Because these events were not compared with an independent foot-contact reference, they were treated as preliminary diagnostic outputs rather than validated heel-strike or toe-off events.

The event-detection stage was kept separate from the reconstructed trajectories so that gait-event definitions could be revised without repeating acquisition, calibration, or 3D reconstruction.

### 8.3 Joint Kinematics

When the reconstructed keypoint configuration permits reliable segment definition, joint angles are calculated from the vectors connecting neighboring anatomical landmarks.

Joint coordinates for the hips, knees, ankles, pelvis, and trunk were retained in the reconstructed skeleton. In this study, these landmarks were used primarily to characterize whole-body progression and lower-limb trajectory structure; joint-angle validity was not evaluated against an independent biomechanical reference.

### 8.4 Gait Symmetry and Variability

Repeated left and right gait cycles allow characterization of bilateral symmetry and stride-to-stride variability. [2-6]

Bilateral ankle trajectories were retained to describe the alternating stepping pattern observed during level walking. Formal symmetry and stride-to-stride reliability analyses were not applied because the study did not include an independent gait-event reference or repeated-trial reliability design.

## 9. Experimental Validation

We organized validation in the same order as the measurement pipeline so that calibration, synchronization, geometric reconstruction, and gait-analysis errors can be examined separately [2,3,6,11].

### 9.1 Experiment 1 — Intrinsic Calibration Accuracy

We calibrated the two Arducam IMX477 cameras independently at the acquisition resolution used for recording (1280 × 720 pixels). We used a physical ChArUco target with known metric dimensions. The calibration board contained 7 × 5 squares, with a square length of 30 mm and a marker length of 22 mm, and was generated using the DICT_5X5_100 ArUco dictionary.

For each camera, we moved and rotated the ChArUco target through different regions of the image and acquired views at different orientations and distances. This was done to distribute calibration observations across the field of view and to provide the geometric variation required to estimate focal length, principal point, and lens distortion.

The calibration routine was configured to collect at least 20 valid images. A minimum of 10 accepted images was required before calibration could be performed. A view was accepted when at least six ArUco markers and eight interpolated ChArUco corners were detected. We estimated the intrinsic matrix and distortion coefficients with OpenCV and retained the OpenCV root-mean-square (RMS) calibration error and mean reprojection error for each run.

The intrinsic matrix for each camera was defined as

$$K = \begin{bmatrix} f_{\mathrm{x}} & 0 & c_{\mathrm{x}} \\ 0 & f_{\gamma} & c_{\gamma} \\ 0 & 0 & 1 \end{bmatrix}$$

where $f_x$ and $f_{\gamma}$ are the focal lengths expressed in pixels and $c_x$ and $c_{\gamma}$ define the principal point. Lens distortion was represented by the OpenCV distortion vector $D = [k_1, k_2, p_1, p_2, k_3]$.

For each accepted calibration view, we compared the detected ChArUco image points with the corresponding points projected using the estimated camera model. Mean reprojection error was calculated as

$$E_{reproj} = \sqrt{\frac{1}{N} \sum_{i=1}^{N} \|p_{\mathrm{i}} - \hat{p}_{\mathrm{i}}\|^2}$$

where $p_i$ is the detected image point, $\hat{p}_i$ is the point predicted by the calibrated camera model, and $N$ is the number of image points included in the calculation.

The calibration procedure produced sub-pixel errors for both cameras. In one independent calibration of cam_01, 23 images were accepted and the OpenCV RMS was 0.1152 pixels, with a mean reprojection error of 0.0992 pixels. In the 23-view dataset subsequently used for the two-camera calibration, cam_01 produced an RMS of 0.1327 pixels and a mean reprojection error of 0.1153 pixels. For the same dataset, cam_02 produced an RMS of 0.1641 pixels and a mean reprojection error of 0.1401 pixels (Table 4).

For the 23-view dataset, the intrinsic matrix estimated for cam_01 was

$$K_1 = \begin{bmatrix} 1257.0374 & 0 & 683.5987 \\ 0 & 1254.6404 & 389.7294 \\ 0 & 0 & 1 \end{bmatrix}$$

$$D_1 = [-0.3941061, 0.2352428, 0.0002407, -0.0019260, -0.0267352]$$

The intrinsic matrix estimated for cam_02 was

$$K_2 = \begin{bmatrix} 1240.4415 & 0 & 661.0049 \\ 0 & 1252.6062 & 364.2103 \\ 0 & 0 & 1 \end{bmatrix}$$

For the 23-view calibration dataset, cam_02 produced an RMS of 0.1641 pixels and a mean reprojection error of 0.1401 pixels. The calibration outputs were stored with the corresponding intrinsic matrix and distortion parameters and were subsequently used in the multi-camera reconstruction pipeline.

These measurements quantify how closely the calibrated camera models reproduce the observed ChArUco points. The physical target also provides the metric reference used by the subsequent stereo-calibration procedure. Reprojection error, however, is not used as a substitute for 3D accuracy. Metric reconstruction accuracy is evaluated separately using known physical distances and reference points distributed within the capture volume.

| Calibration / camera | Images | OpenCV RMS (px) | Mean reprojection error (px) |
| --- | --- | --- | --- |
| cam_01 intrinsic calibration | 23 | 0.1152 | 0.0992 |
| cam_01, 23-view two-camera dataset | 23 | 0.1327 | 0.1153 |
| cam_02, 23-view two-camera dataset | 23 | 0.1641 | 0.1401 |

Table 4.Intrinsic calibration results obtained using the physical ChArUco target.

## 9.2 Experiment 2 — Temporal Synchronization

We evaluated temporal synchronization between the two cameras using the timing information recorded by the acquisition system. The two Arducam IMX477 cameras were operated at a nominal acquisition rate of 30 frames/s, corresponding to a nominal frame period of 33.33 ms. Video was acquired at 1280 × 720 pixels using MJPG compression through OpenCV and the Windows DirectShow backend. Camera identity was maintained using the experimental roles cam_01 (left) and cam_02 (right), independently of the temporary camera indices assigned by Windows.

For each recording session, the acquisition application stored the two video streams together with a timestamps.csv file containing the timing information associated with the acquired frames. Temporal correspondence was therefore determined from the recorded timestamps rather than assuming that equal frame numbers in the two video files represented exactly the same acquisition instant.

Frames from cam_01 and cam_02 were paired according to their temporal correspondence. For each matched frame pair, the absolute inter-camera temporal offset was calculated as

$$\Delta t_i = \left| t_{1,i} - t_{2,j} \right|$$

where $t_{1,i}$ and $t_{2,j}$ represent the timestamps associated with the corresponding frames from cam_01 and cam_02, respectively. Because the cameras were operated at 30 frames/s, the nominal duration of one frame was

$$T_{frame} = \frac{1}{30} = 33.33 \, ms$$

The temporal offset was also expressed relative to the nominal frame period as

$$\varepsilon_{frame,i} = \frac{\Delta t_i}{33.33 \, ms}$$

A total of 784 timestamp-matched frame pairs were available in the synchronization dataset. Across these pairs, the mean absolute inter-camera temporal offset was 14.63 ms (SD = 1.88 ms). The median offset was 14.10 ms, the 95th percentile was 18.14 ms, and the maximum observed offset was 26.80 ms. The minimum measured offset was 11.60 ms.

Relative to the nominal 33.33-ms frame period, the mean temporal offset corresponded to 0.439 frames, the 95th percentile to 0.544 frames, and the maximum observed offset to 0.804 frames. None of the 784 matched frame pairs exceeded one nominal frame period; therefore, 0% of the analyzed pairs had an inter-camera offset greater than 33.33 ms.

The signed temporal differences were positive throughout the analyzed dataset, ranging from 11.60 to 26.80 ms. Thus, cam_02 was consistently timestamped after cam_01 in this recording. The direction and relatively narrow distribution of the offsets indicate a systematic temporal displacement between the two acquisition streams rather than large random frame-to-frame timing variations.

The observed temporal displacement should be distinguished from the timestamp-matching tolerance used by the reconstruction software. The processing pipeline permits a maximum temporal difference of 35 ms when associating observations between cameras. This value represents an acceptance threshold for frame matching and is not a measurement of synchronization accuracy. In the present dataset, the largest measured timestamp offset was 26.80 ms and therefore remained below both the configured 35-ms matching tolerance and the 33.33-ms duration of one nominal video frame.

The timestamp analysis showed that the implemented acquisition and reconstruction pipeline maintained software-level frame correspondence within one nominal frame for all 784 analyzed frame pairs. These timestamp differences characterize temporal correspondence in the acquisition software and should not be interpreted as a direct measurement of simultaneous sensor exposure. No independent optical sensor-exposure synchronization test was performed in the present study.

| Quantity | Measured value / status |
| --- | --- |
| Camera configuration | cam_01 (left), cam_02 (right) |
| Acquisition resolution | 1280 × 720 pixels |
| Acquisition format | MJPG |
| Acquisition frame rate | 30 frames/s |
| Nominal frame period | 33.33 ms |
| Timestamp recording | timestamps.csv stored with each session |
| Timestamp-matched frame pairs analyzed | 784 |
| Mean inter-camera offset | 14.63 ms |
| Standard deviation | 1.88 ms |
| Median inter-camera offset | 14.10 ms |
| Minimum inter-camera offset | 11.60 ms |
| 95th percentile | 18.14 ms |
| Maximum inter-camera offset | 26.80 ms |
| Mean offset relative to frame period | 0.439 frames |
| 95th percentile relative to frame period | 0.544 frames |
| Maximum offset relative to frame period | 0.804 frames |
| Frame pairs with offset >33.33 ms | 0/784 (0%) |
| Direction of signed offset | cam_02 consistently after cam_01 |
| Signed offset range | +11.60 to +26.80 ms |
| Configured timestamp-matching tolerance | 35.0 ms |

Table 5.Temporal synchronization performance obtained from the timestamp-matched two-camera recording.

## 9.3 Experiment 3 — Geometric 3D Reconstruction Accuracy

We evaluated geometric reconstruction using the corridor-global calibration implemented for the two experimental camera configurations. For each camera, visible physical reference locations were associated with manually selected image coordinates and measured $X$, $Y$, and $Z$ coordinates in metres. Camera pose was estimated independently using iterative PnP with RANSAC (2,000 iterations, 0.999 confidence, 10-pixel reprojection threshold) and was refined using the retained inliers. The common coordinate system defined $X$ as the corridor-longitudinal direction, $Y$ as the lateral direction, and $Z$ as the vertical direction.

For the level-walking configuration, 12 physical correspondences were entered for each camera and 9 were retained as RANSAC inliers. Mean inlier reprojection error was 1.862 px for cam_01 and 2.924 px for cam_02, and the estimated inter-camera baseline was 3.058 m. For the stair configuration, all 9 correspondences were retained for each camera, with mean reprojection errors of 1.648 px and 2.315 px and a baseline of 1.632 m.

After camera-pose estimation, the recovered projection matrices were used to triangulate synchronized 2D anatomical landmarks in the common metric coordinate system. A separate floor homography was derived for $Z = 0$ to support mapping on the corridor floor plane; this planar constraint was not applied to the full 3D PnP camera-pose estimation.

The calibration correspondences were used to estimate camera pose and therefore were not treated as an independent volumetric validation dataset. Reprojection residuals are reported as image-space calibration-fit measures rather than converted into three-dimensional positional RMSE.

As an external physical-scale check, the stair-descent reconstruction was compared with the measured staircase geometry. The staircase contained 11 steps of 0.18 m, corresponding to a measured vertical drop of 1.98 m. The reconstructed global $Z$ drop was 1.434 m, giving an absolute difference of 0.546 m (27.56%). A local ankle-height analysis produced eight candidate step-height transitions with a mean of 0.171 m (SD = 0.012 m), corresponding to a mean absolute difference of approximately 8.6 mm from the 0.18-m physical step height. The local step-height analysis was diagnostic and was not treated as a validated stair-contact algorithm.

These measurements provide calibration-fit evidence and a physical-scale comparison for the reconstructed motion while keeping the limits of the available reference data explicit. Independent held-out three-dimensional reference points distributed throughout the capture volume were not acquired.

| **Quantity** | **Measured value / status** |
| --- | --- |
| Level-walking correspondences / inliers | 12 / 9 per camera |
| Level cam_01 reprojection error | 1.862 px |
| Level cam_02 reprojection error | 2.924 px |
| Level inter-camera baseline | 3.058 m |
| Stair correspondences / inliers | 9 / 9 per camera |
| Stair cam_01 reprojection error | 1.648 px |
| Stair cam_02 reprojection error | 2.315 px |
| Stair inter-camera baseline | 1.632 m |
| Measured staircase vertical drop | 1.98 m |
| Reconstructed global Z drop | 1.434 m; absolute difference 0.546 m (27.56%) |
| Mean diagnostic local step height | 0.171 ± 0.012 m; mean absolute difference ≈8.6 mm from 0.18 m |

Table 6. Geometric reconstruction evidence from corridor-global calibration and the measured stair reference.

## 9.4 Experiment 4 — Level-Walking 3D Reconstruction

To evaluate operation of the complete pipeline during level human locomotion, we recorded a walking trial within the calibrated corridor and reconstructed the participant's movement in three dimensions. The participant traversed the corridor while being simultaneously observed from two camera viewpoints with an overlapping field of view (Figure 7). The objective of this experiment was to determine whether the implemented acquisition, temporal correspondence, camera calibration, 2D pose-estimation, and multi-view triangulation procedures could produce a continuous and quantitatively interpretable 3D representation of human walking.

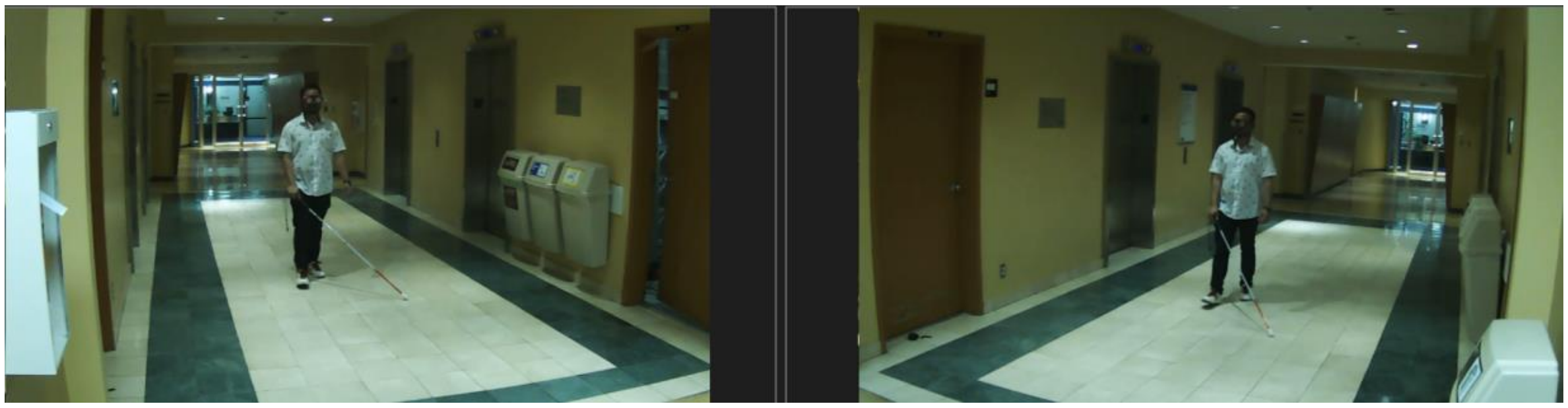

Figure 7. Two-camera recording of the level-walking trial in the calibrated corridor.

We analyzed session session_20260803_135633 using the three-dimensional reconstruction stored in pose_3d_corridor_full. The reconstructed coordinate system was decomposed into progression, lateral, and vertical axes. The estimated progression axis was [0.9998, 0.0136, 0.0177], and the dominant progression component accounted for 99.99% of trajectory variance. This indicates that the reconstructed movement was strongly dominated by forward progression along the corridor.

The automatically identified walking interval extended from 0.61 to 18.11 s, corresponding to a duration of 17.50 s. During this interval, the reconstructed pelvis advanced 11.20 m along the estimated direction of progression. The reconstructed path length was 11.60 m. Mean progression speed was 0.663 m/s and median progression speed was 0.753 m/s. The temporal progression and speed profiles are shown in Figures 7A and 7B.

Movement orthogonal to the principal walking direction remained comparatively small. The reconstructed lateral range was 0.186 m (SD = 0.033 m), whereas the vertical range was 0.098 m (SD = 0.015 m). The large proportion of variance explained by the progression axis together with the smaller lateral and vertical excursions demonstrates that the reconstructed trajectory preserved the expected predominantly forward structure of level corridor walking. The corresponding lateral and vertical components are shown in Figure 7C.

A preliminary ankle-progression analysis identified 30 candidate step events, including 16 left-side and 14 right-side events. These detections corresponded to a diagnostic cadence of 102.87 steps/min and a mean detected step time of 0.587 s. These values demonstrate that the reconstructed lower-limb trajectories contain temporal structure from which candidate gait measures can be derived.

The step-related outputs are interpreted conservatively. The current ankle-progression detector has not yet been validated against manually annotated gait events or an independent motion-analysis reference. Consequently, the detected events are reported as preliminary diagnostic outputs rather than validated heel-strike, toe-off, step-time, or cadence measurements.

For visualization of the reconstructed walking trajectory, a Savitzky-Golay filter was applied to contiguous valid pelvis samples using a 21-sample window and a third-order polynomial. The filter was used only to reduce frame-to-frame visual noise in Figure 7D; quantitative values reported in Table 7 remain those obtained from the original level-walking diagnostic analysis. Missing-data discontinuities were not bridged by interpolation.

Overall, the level-walking experiment demonstrated end-to-end operation of the multi-camera reconstruction pipeline during human locomotion. A continuous 3D trajectory was recovered through the corridor, the dominant direction of progression was preserved, and preliminary spatiotemporal information was extracted from the reconstructed body landmarks.

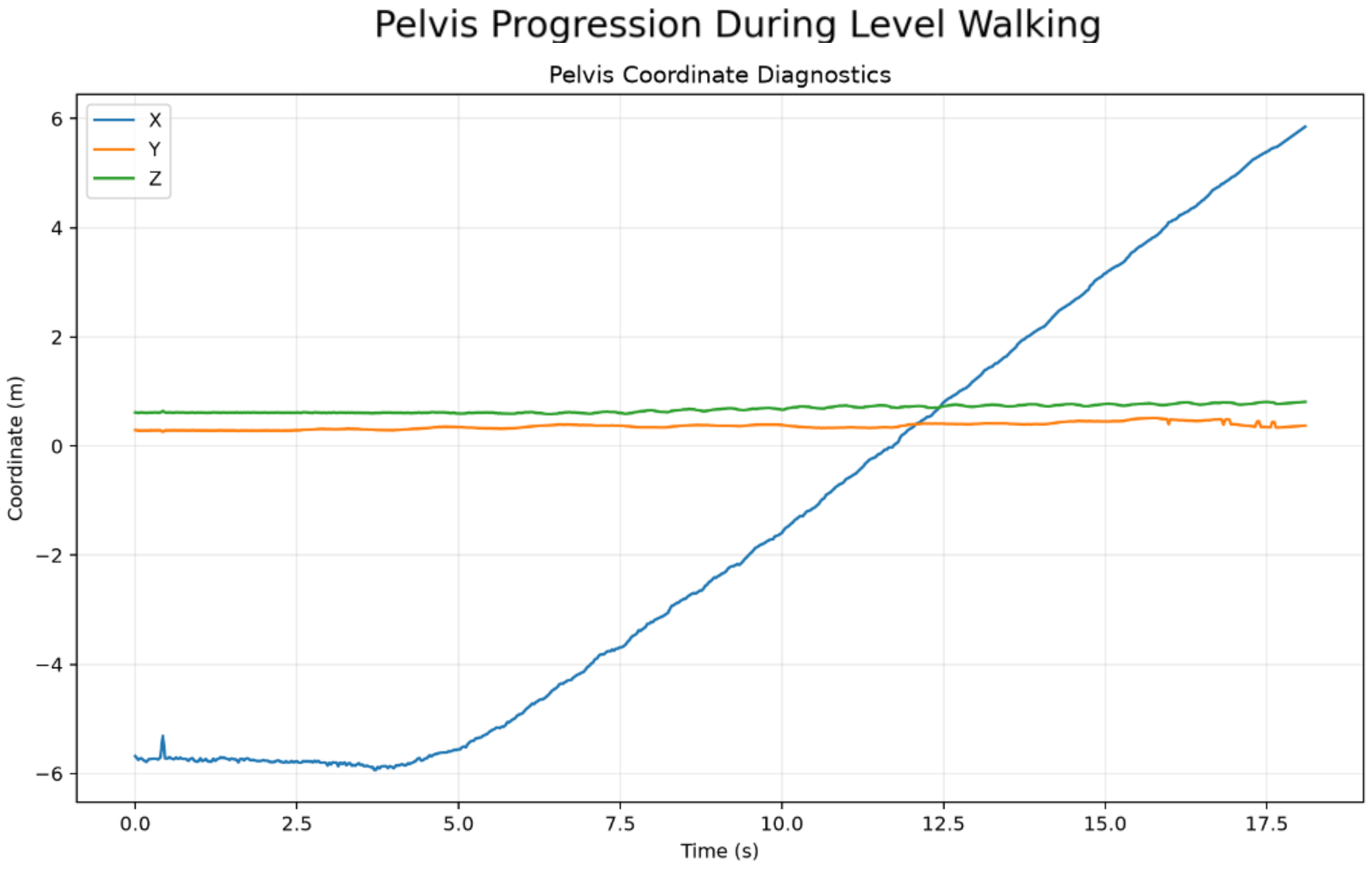

Figure 7A. Filtered pelvis progression during the level-walking trial. The reconstructed progression coordinate increases continuously through the detected walking interval; the raw trajectory is shown with reduced visual emphasis for reference.

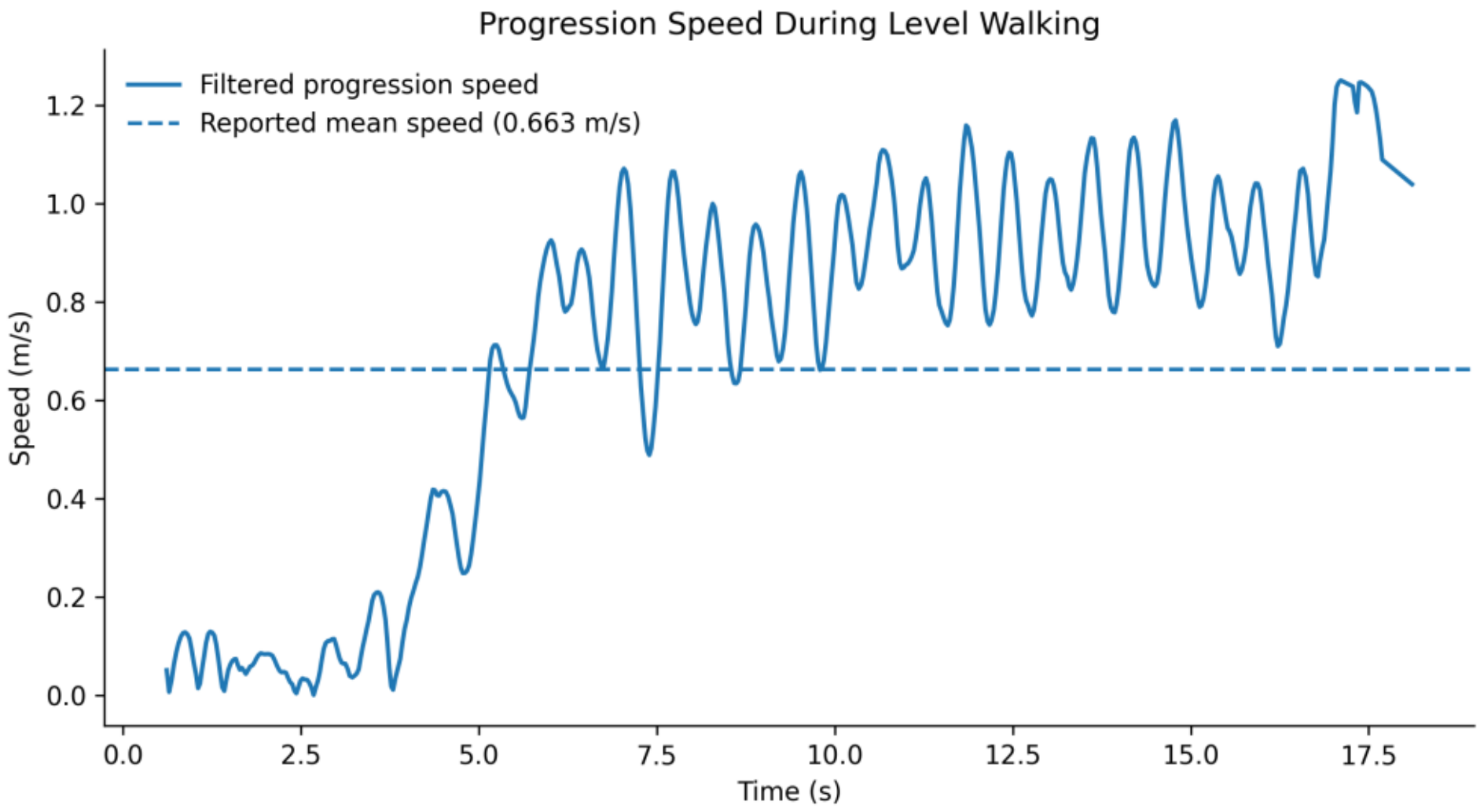

Figure 7B. Progression-speed profile during the level-walking trial. The displayed trajectory was derived from the visualization-filtered progression signal. The dashed line indicates the mean progression speed (0.663 m/s) reported by the original diagnostic analysis.

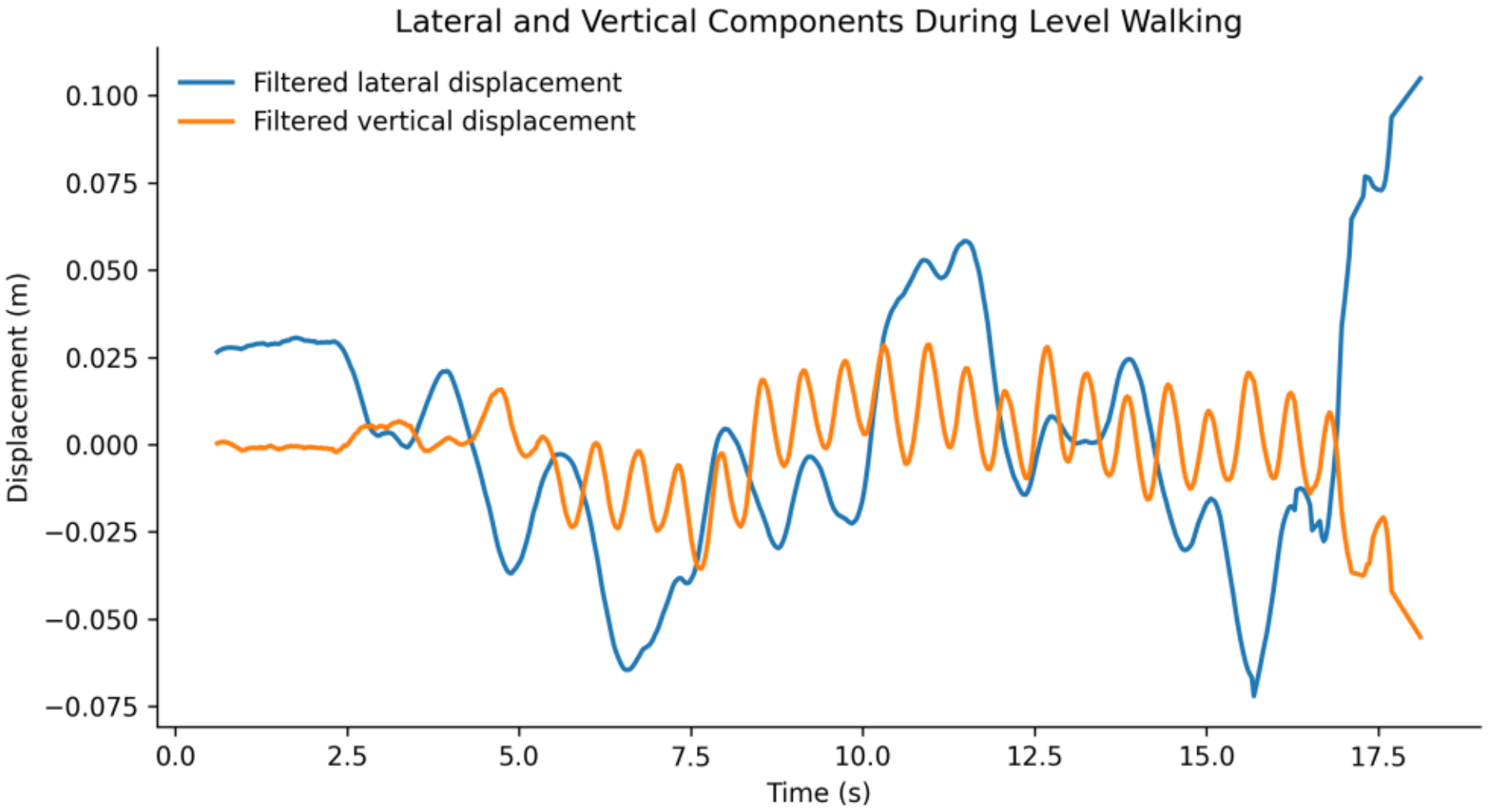

Figure 7C. Filtered lateral and vertical pelvis components during level walking. These components remained small relative to the approximately 11.20-m forward progression, illustrating the predominantly longitudinal structure of the reconstructed corridor trajectory.

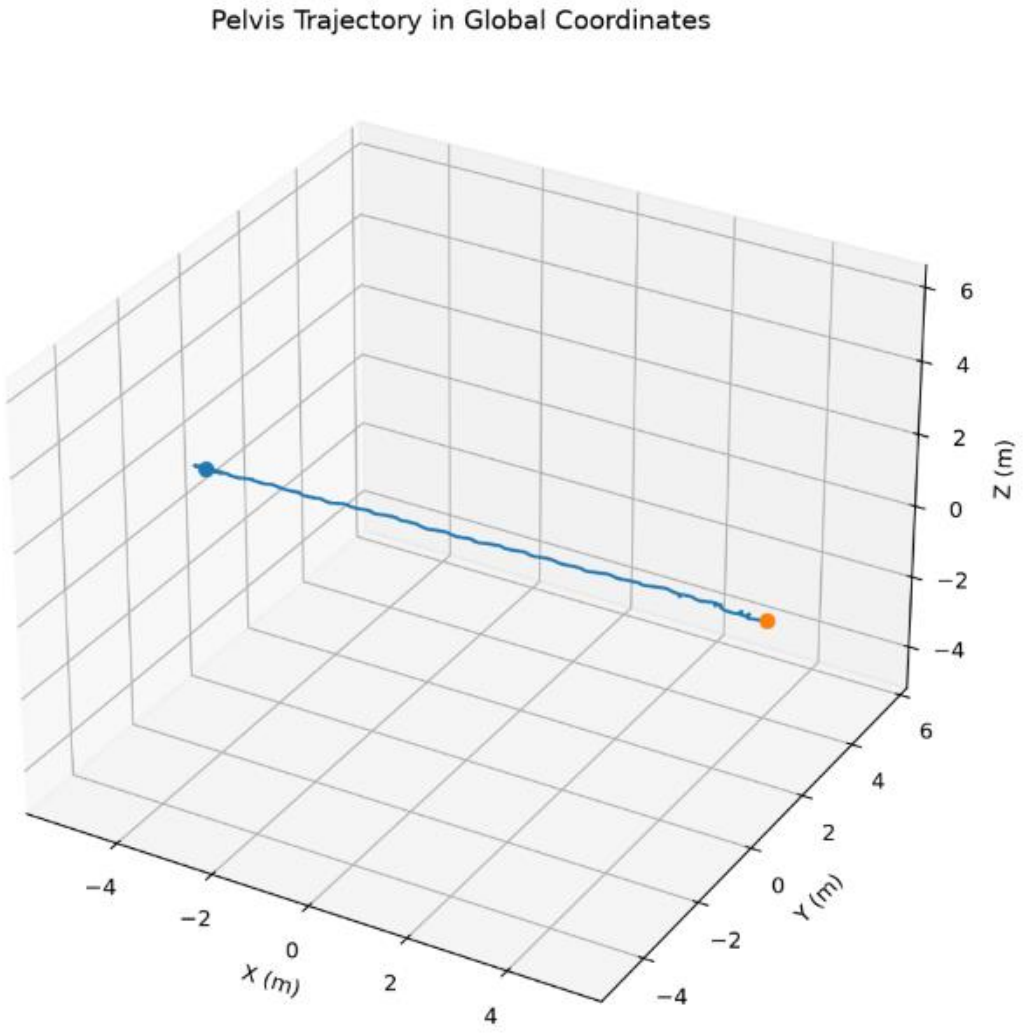

Figure 7D. Three-dimensional pelvis trajectory during the level-walking trial expressed in progression, lateral, and vertical coordinates. The filtered trajectory illustrates the continuous forward path recovered by the multi-camera reconstruction pipeline.

| **Quantity** | **Measured value / status** |
| --- | --- |
| Session | session_20260803_135633 |
| Analysis type | level_walking_diagnostic |
| 3D reconstruction directory | pose_3d_corridor_full |
| Progression variance explained | 99.99% |
| Walking interval | 0.61–18.11 s |
| Walking duration | 17.50 s |
| Progression displacement | 11.20 m |
| Reconstructed path length | 11.60 m |
| Mean progression speed | 0.663 m/s |
| Median progression speed | 0.753 m/s |
| Lateral range | 0.186 m |
| Lateral SD | 0.033 m |

| Quantity | Measured value / status |
| --- | --- |
| Vertical range | 0.098 m |
| Vertical SD | 0.015 m |
| Candidate step count | 30 |
| Left / right candidate events | 16 / 14 |
| Diagnostic cadence | 102.87 steps/min |
| Mean detected step time | 0.587 s |

Table 7.Level-walking 3D reconstruction results from the diagnostic corridor trial.

## 9.5 Experiment 5 — Pilot Stair-Locomotion Capture

As a proof of concept, we evaluated whether the two-camera acquisition and three-dimensional reconstruction pipeline could represent locomotion involving simultaneous forward progression and vertical displacement. We recorded a participant descending a staircase while using a long cane, with the movement simultaneously observed from two camera viewpoints (Figure 8). We analyzed a stair-descent recording from session session_20260803_131612. The diagnostic reconstruction was expressed in the corridor global coordinate system in meters. The physical staircase contained 11 steps with a measured step height of 0.18 m, corresponding to a total independently measured vertical drop of 1.98 m.

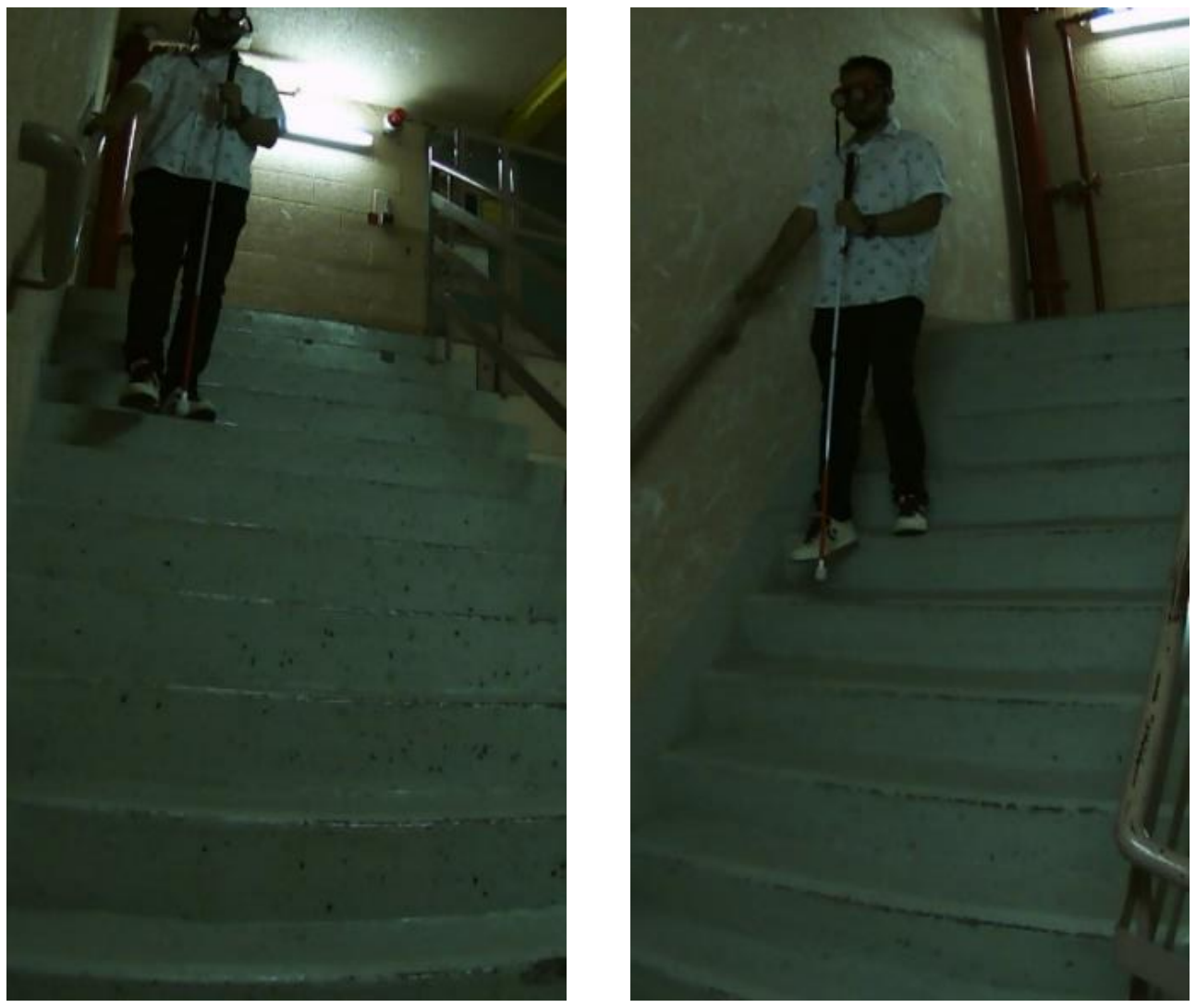

Figure 8. Pilot stair-locomotion capture from the two synchronized camera viewpoints. Representative frames from the two-camera recording during stair descent.

The reconstructed pelvis trajectory contained 730 valid samples. From the first to the last available pelvis position, the reconstructed displacement was 1.919 m, 0.180 m, and -1.434 m along the three global coordinate axes, respectively. The resulting three-dimensional displacement magnitude was 2.403 m, while the horizontal displacement in the $XY$ plane was 1.928 m. The reconstructed global *Z-axis* drop was 1.434 m, and the trajectory formed a descent angle of 36.65 degrees relative to the horizontal plane. The filtered three-dimensional pelvis trajectory is shown in Figure 8D.

An automatic analysis of the principal stair-descent interval identified a segment extending from 12.79 to 22.34 s, with a duration of 9.55 s. Within this interval, pelvis height changed from 0.570 m to -0.971 m, corresponding to a reconstructed vertical decrease of 1.542 m (see Figure 8). Principal-component analysis of the complete pelvis trajectory showed that the dominant motion axis accounted for 99.62% of trajectory variance, consistent with a strongly directed descent trajectory. This principal axis was used only to characterize the dominant direction of movement and was not assumed to represent the physical vertical axis. The corresponding filtered pelvis vertical profile is shown in Figure 8A.

We compared the global reconstructed vertical displacement with the independently measured staircase height without applying any scale correction or forcing the reconstructed trajectory to match the reference geometry. For reconstructed vertical drop $z_{rec}$ and physical reference drop $z_{ref}$, the signed and absolute errors were defined as

$$e = z_{rec} - z_{ref}$$

$$E_{abs} = \left| z_{rec} - z_{ref} \right|$$

Using the complete pelvis trajectory, the reconstructed global $Z$ drop was 1.434 m compared with the physical reference of 1.98 m. The signed error was -0.546 m and the absolute error was 0.546 m, corresponding to an absolute percentage error of 27.56%. This result shows that the pilot reconstruction captured the expected direction and substantial vertical component of the descent, but also demonstrates that the global metric trajectory should not yet be interpreted as a validated stair-height measurement.

We additionally examined the vertical ankle trajectories for plateau-like regions corresponding to periods of support at different stair heights. The diagnostic algorithm identified 12 candidate plateaus for each ankle. After grouping similar heights, five left-ankle levels and six right-ankle levels were obtained, producing nine combined support levels and eight estimated transitions between adjacent levels. The eight estimated step-height transitions were 0.197, 0.170, 0.167, 0.173, 0.167, 0.157, 0.166, and 0.176 m. Filtered ankle profiles and the detected support plateaus are shown in Figures 9B and 9C.

The mean estimated step height was 0.171 m (SD = 0.012 m), and the median was 0.168 m. Relative to the measured physical step height of 0.180 m, the mean estimate differed by 0.0086 m (8.6 mm), corresponding to an absolute percentage difference of 4.76%. This local level-to-level estimate was substantially closer to the physical stair dimension than the global pelvis-based vertical-drop estimate.

Preliminary ankle-transition diagnostics detected 4 candidate events for the left ankle and 5 for the right ankle. These events were identified from local changes in ankle height and vertical velocity. Because they have not been compared with manually annotated foot-contact events or an independent reference system, they are not reported as heel-strike, toe-off, or validated stair-contact events.

For visualization of the reconstructed trajectories, we applied a Savitzky-Golay smoothing filter to contiguous valid samples (pelvis: 21-sample window, third-order polynomial; ankle trajectories: 11-sample window, second-order polynomial) Figure 8C and Figure 8D. Filtering was used only to improve visualization of the temporal and spatial trajectories; all quantitative values reported in Table 8 were retained from the original diagnostic analysis. Missing-data gaps were preserved rather than interpolated across discontinuities.

Overall, the stair-descent trial demonstrates that the implemented multi-view pipeline can reconstruct three-dimensional lower-body motion during locomotion outside level walking. The pelvis trajectory reproduced the downward progression of the participant, and the ankle trajectories contained repeated height levels consistent with successive stair supports. The comparison with the known staircase geometry also provides an important diagnostic result: local reconstructed step-height differences were close to the measured 0.18-m step height, whereas the total global vertical displacement remained underestimated. We therefore use this experiment as a proof of concept and as a diagnostic of the current reconstruction geometry, not as evidence of validated stair-gait measurement. Formal stair-gait validation will require repeated trials and independent annotation or measurement of stair contacts, temporal events, and three-dimensional landmark positions.

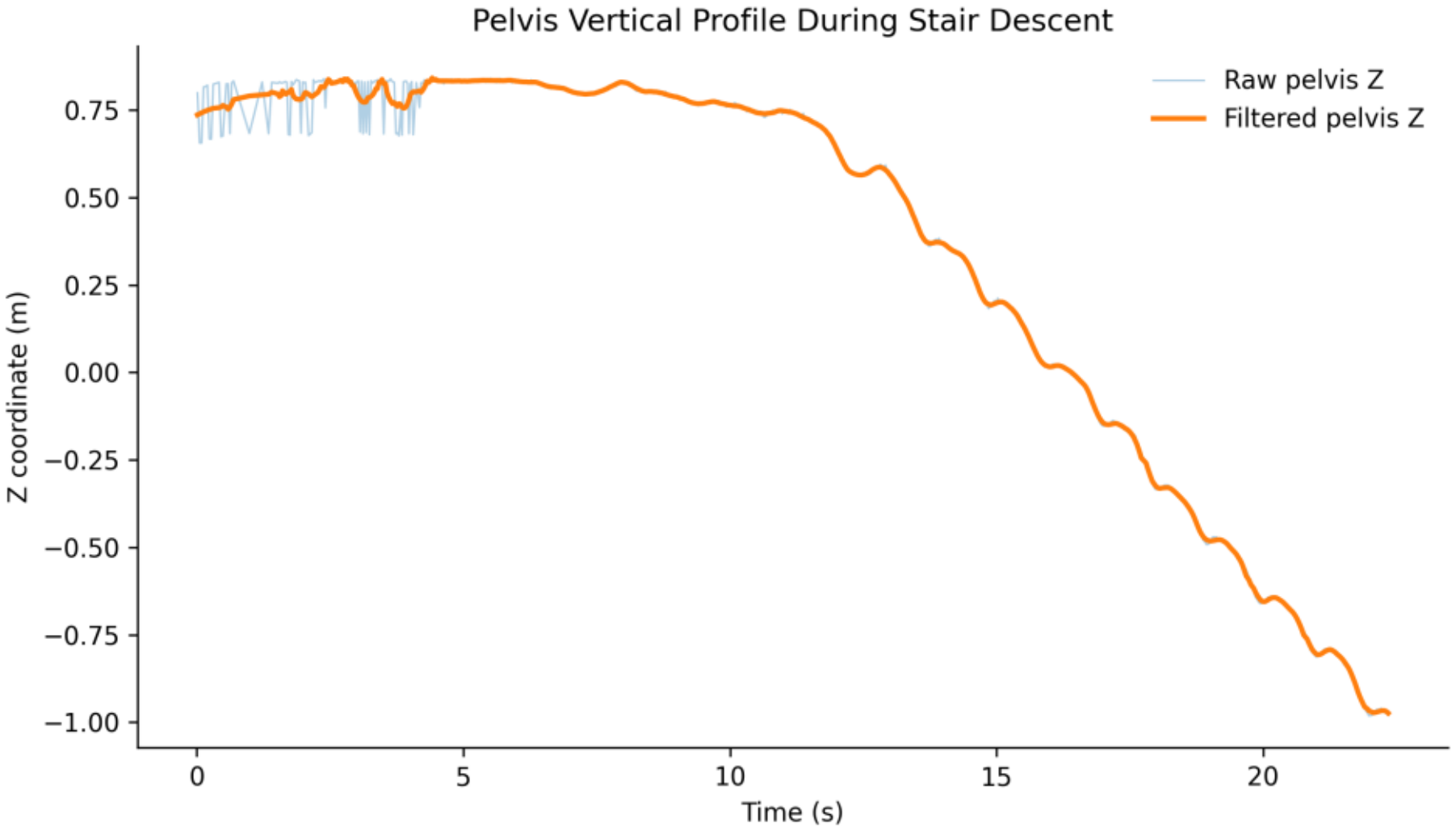

Figure 8A. Pelvis vertical profile during the pilot stair-descent trial. Raw reconstructed pelvis height is shown together with the visualization-only Savitzky-Golay filtered trajectory.

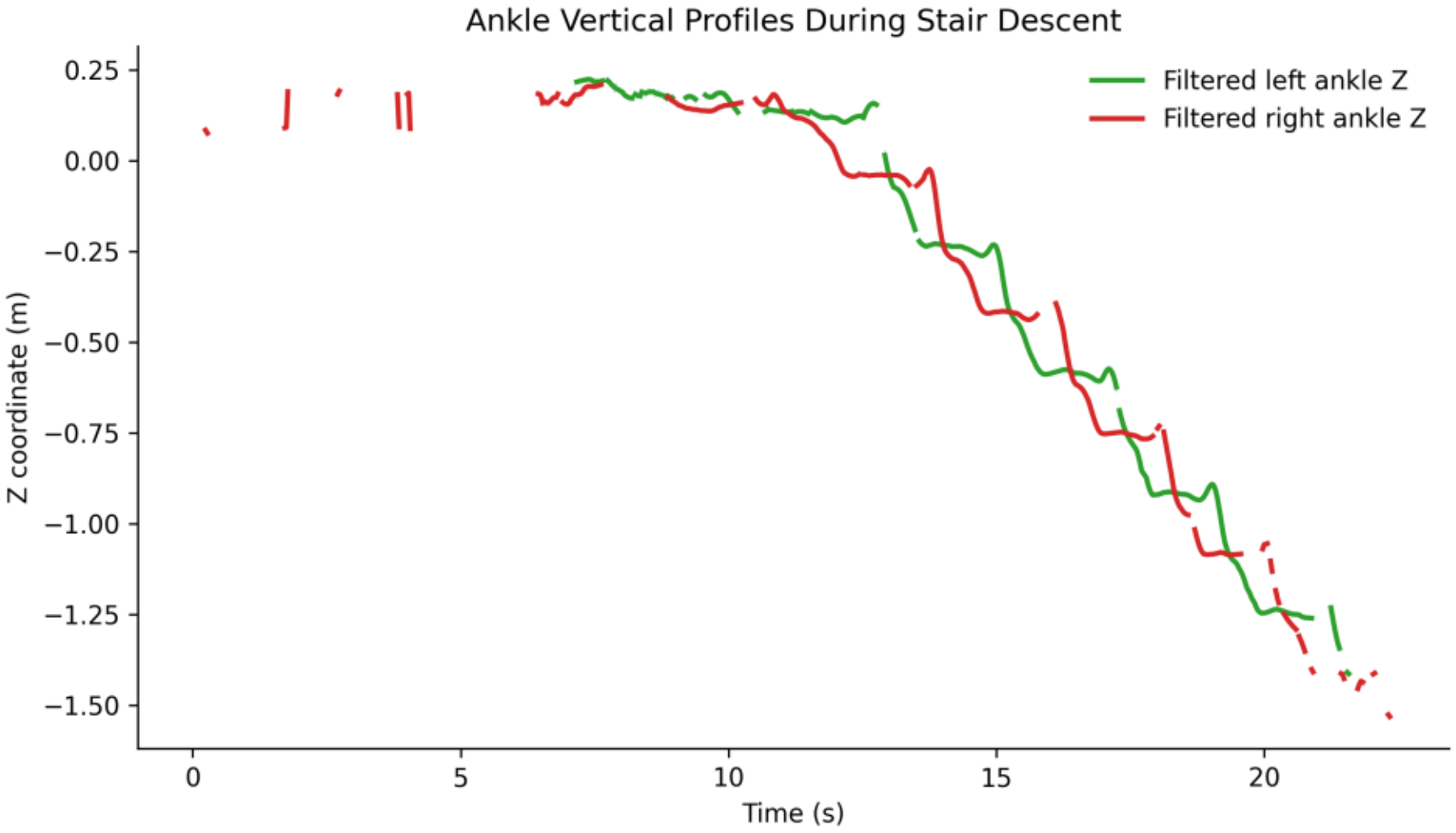

Figure 8B. Left and right ankle vertical profiles during stair descent. Raw trajectories are shown with reduced visual emphasis for reference.

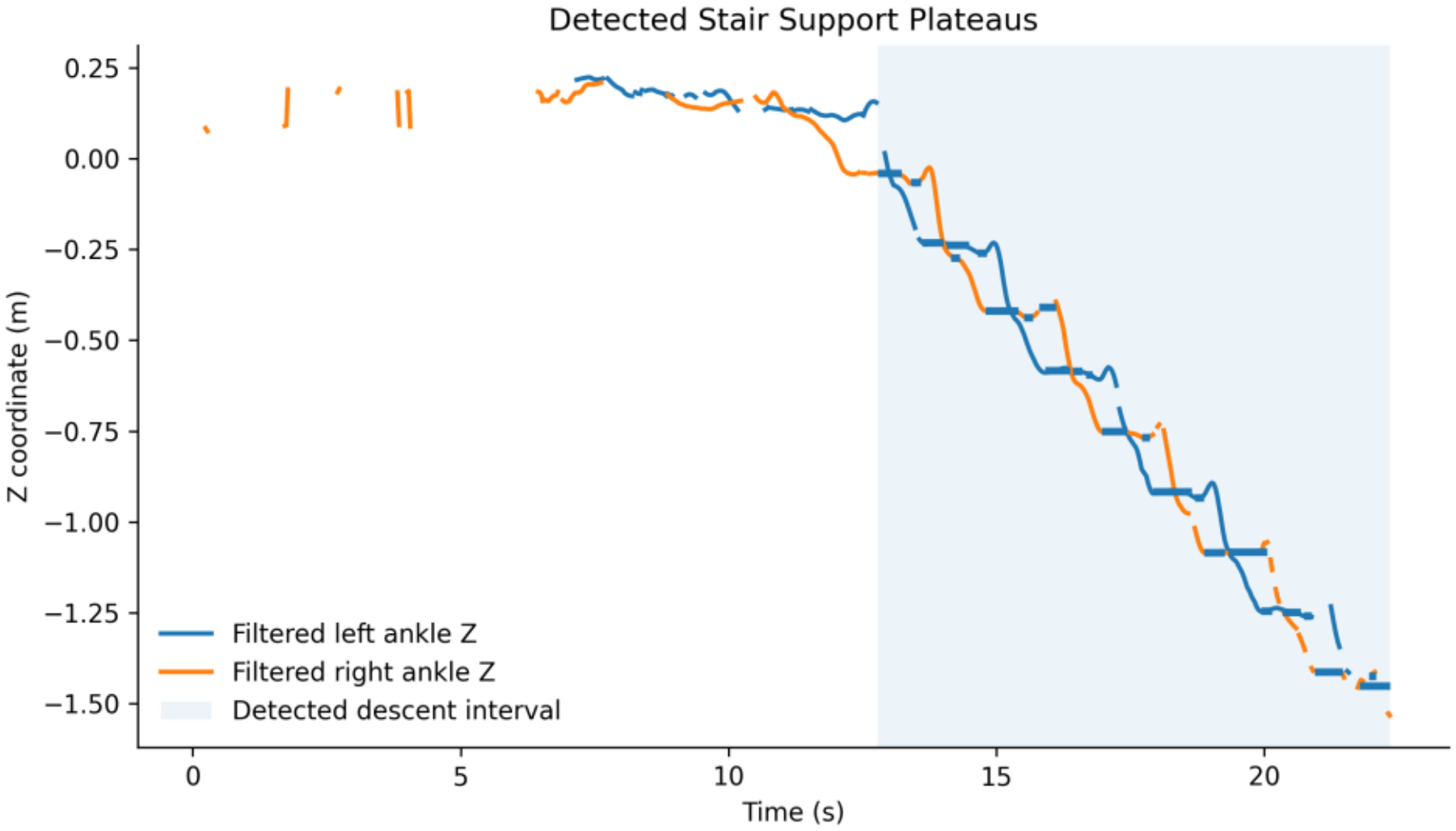

Figure 8C. Diagnostic stair-support plateaus identified from the ankle-height trajectories.

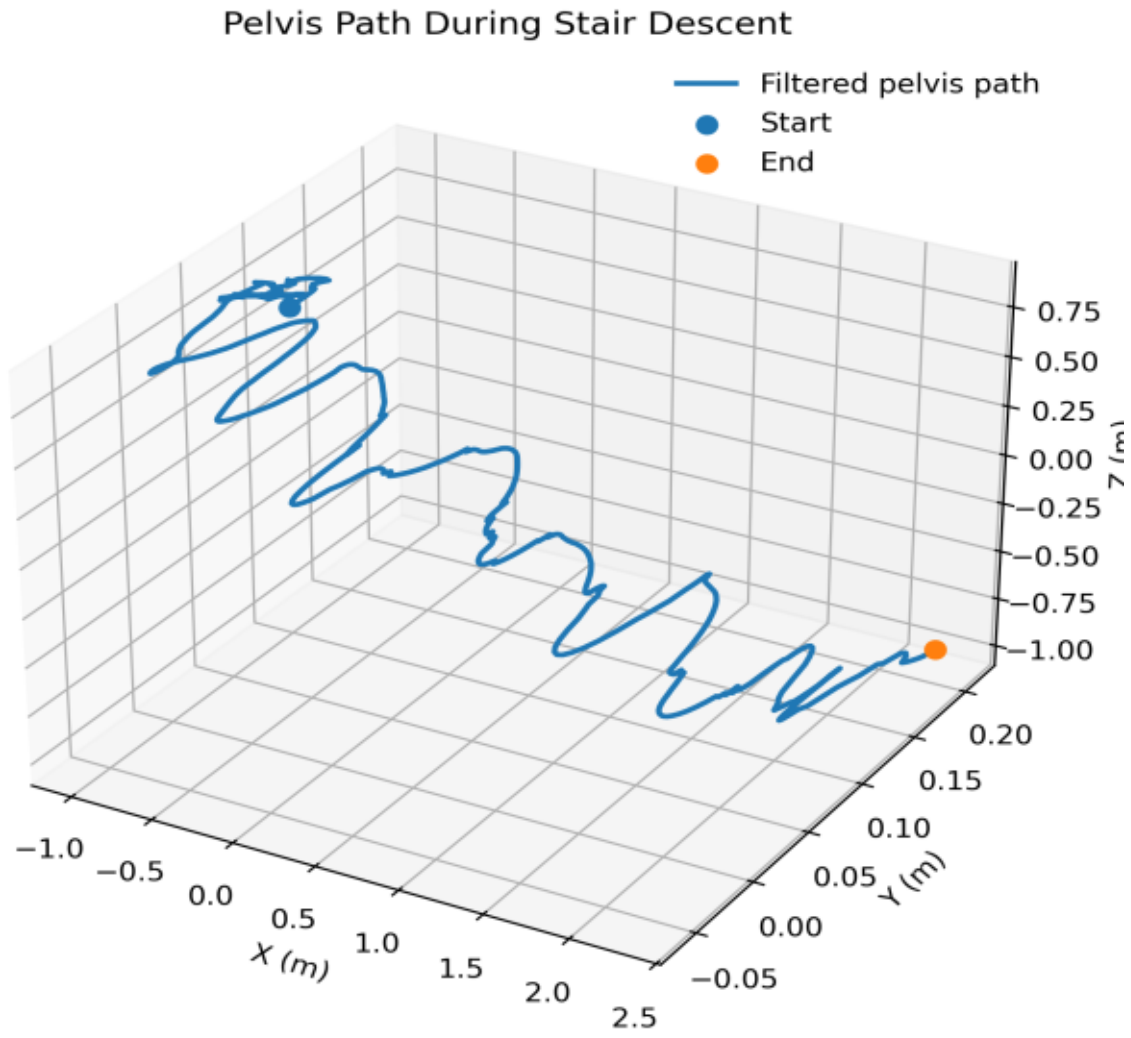

Figure 8D. Filtered three-dimensional pelvis path during stair descent in the corridor-global coordinate system.

| Quantity | Measured value / status |
| --- | --- |
| Session | session_20260803_131612 |
| Analysis type | stair_descent_diagnostic |
| Coordinate system / units | corridor_global / meters |
| Physical staircase | 11 steps |
| Measured physical step height | 0.180 m |
| Measured total vertical drop | 1.98 m |
| Valid pelvis trajectory samples | 730 |
| Total reconstructed 3D displacement | 2.403 m |
| Horizontal XY displacement | 1.928 m |
| Global reconstructed Z drop | 1.434 m |
| Descent angle from horizontal | 36.65° |
| Automatically detected descent interval | 12.79-22.34 s |
| Detected descent duration | 9.55 s |
| Pelvis Z drop within detected interval | 1.542 m |
| Global vertical-drop signed error | -0.546 m |
| Global vertical-drop absolute error | 0.546 m |
| Global vertical-drop absolute percent error | 27.56% |
| Dominant trajectory variance explained | 99.62% |
| Left / right candidate ankle plateaus | 12 / 12 |
| Combined ankle support levels | 9 |
| Estimated step transitions | 8 |
| Mean estimated step height | 0.171 m |
| SD of estimated step heights | 0.012 m |
| Median estimated step height | 0.168 m |
| Mean step-height absolute difference | 0.0086 m (8.6 mm) |
| Mean step-height absolute percent difference | 4.76% |
| Preliminary left / right ankle events | 4 / 5 |

Table 8. Pilot stair-locomotion reconstruction and diagnostic comparison with measured staircase geometry.

## 10. Evaluation Metrics and Statistical Analysis

We evaluated system performance at the calibration, temporal-synchronization, geometric-reconstruction, pose-reconstruction, and gait-analysis levels. The evaluation metrics were selected according to the outputs generated at each stage of the processing pipeline and the reference information available for the corresponding experiment.

Calibration performance was quantified from the reprojection residuals obtained during intrinsic and corridor-global calibration. For intrinsic calibration, we reported the RMS reprojection error and mean reprojection error for each camera. For corridor-global calibration, the measured three-dimensional reference points were projected into the camera images using the estimated intrinsic and extrinsic parameters, and the mean Euclidean distance between the observed and projected image coordinates was calculated in pixels. We also reported the number of reference points retained as inliers by the PnP-RANSAC procedure for each camera.

Temporal synchronization was evaluated from the timestamps recorded for the two video streams. For each matched frame pair, we calculated the absolute temporal offset between cam_01 and cam_02. Synchronization performance was summarized using the mean, median, standard deviation, 95th percentile, and maximum temporal offset. Temporal offsets were also expressed relative to the nominal 33.33-ms frame period at 30 frames/s. These measurements characterize the temporal correspondence of the recorded video streams at the software level and were not interpreted as a direct measurement of simultaneous sensor exposure.

Geometric reconstruction was evaluated from the recovered camera geometry, corridor-global reprojection residuals, and metric three-dimensional reconstruction. Camera centers and the inter-camera baseline were calculated from the estimated extrinsic parameters. Reconstructed coordinates were expressed in metres in the common corridor reference frame, with $X$ representing longitudinal position, $Y$ lateral position, and $Z$ vertical position. Because the physical reference points used for corridor calibration also contributed to camera-pose estimation, their reprojection residuals were treated as calibration-fit measures rather than as an independent estimate of volumetric three-dimensional accuracy. For the stair trial, the reconstructed vertical displacement and automatically derived local step-height estimates were additionally compared with the measured stair geometry as a physical reference.

Pose-reconstruction performance was characterized from the reconstructed COCO-17 anatomical landmarks. For each synchronized frame, the reconstruction pipeline retained the validity of each three-dimensional landmark, the confidence values associated with the corresponding two-dimensional detections, and the reprojection residuals generated during triangulation. Missing or rejected landmarks were retained as missing observations. Representative three-dimensional skeletons and landmark trajectories were evaluated in the common metric coordinate system.

Gait-related measurements were obtained from the reconstructed pelvis and lower-limb trajectories. For level walking, we calculated walking duration, progression displacement, three-dimensional path length, mean and median progression speed, lateral displacement, and trajectory variability. A preliminary ankle-progression procedure was used to identify candidate gait events and to calculate candidate step count, left-right event distribution, mean step interval, and cadence. Because these automatically identified events were not compared with an independent foot-contact reference, event-dependent gait measures were interpreted as preliminary outputs. Descriptive statistics were used to summarize the reconstructed measurements, and no inferential reliability or method-agreement statistics were applied where an independent reference or repeated measurement design was not available.

# 11. Results

The results below report measurements obtained from the implemented two-camera system and the analyzed level-walking and stair-descent recordings. Calibration, synchronization, geometric reconstruction, human pose reconstruction, and gait-related outputs are reported separately so that the evidence available at each stage can be interpreted without extending the conclusions beyond the reference measurements used in this study.

## 11.1 Calibration Performance

Intrinsic calibration produced sub-pixel reprojection errors for both cameras. In an independent cam_01 calibration, 23 accepted images produced an OpenCV RMS of 0.1152 px and a mean reprojection error of 0.0992 px. In the 23-view two-camera calibration dataset, cam_01 produced an RMS of 0.1327 px and a mean reprojection error of 0.1153 px, whereas cam_02 produced an RMS of 0.1641 px and a mean reprojection error of 0.1401 px. The stereo calibration RMS for the paired dataset was 0.2712 px.

| Calibration / camera | Images or pairs | OpenCV RMS (px) | Mean reprojection error (px) |
| --- | --- | --- | --- |
| cam_01 intrinsic calibration | 23 | 0.1152 | 0.0992 |
| cam_01, 23-view two-camera dataset | 23 | 0.1327 | 0.1153 |
| cam_02, 23-view two-camera dataset | 23 | 0.1641 | 0.1401 |

Table 9. Intrinsic and two-camera calibration results obtained with the physical ChArUco target.

## 11.2 Synchronization Performance

| Quantity | Measured value / status |
| --- | --- |
| Acquisition frame rate | 30 frames/s |
| Nominal frame period | 33.33 ms |
| Timestamp recording | timestamps.csv stored with each session |
| Timestamp-matched frame pairs | 784 |
| Mean inter-camera offset | 14.63 ms |
| Median inter-camera offset | 14.10 ms |

| Quantity | Measured value / status |
| --- | --- |
| Maximum inter-camera offset | 26.80 ms |

Table 10. Temporal synchronization results from the 784 timestamp-matched frame pairs.

## 11.3 Three-Dimensional Reconstruction Accuracy

We evaluated the geometric reconstruction stage using the corridor-global calibration implemented for the two-camera recordings. For each camera, we selected visible physical reference points in a captured image and manually entered their measured $X$, $Y$, and $Z$ coordinates in metres. The common coordinate system was defined with $X$ along the longitudinal direction of the corridor, $Y$ along the lateral direction, and $Z$ along the vertical direction. Reference points were placed on the floor and at different vertical positions so that the camera pose was estimated from three-dimensional scene correspondences rather than from the floor plane alone. The exact vertical spacing between the historical reference marks was not retained in the saved calibration output and is therefore not reported.

We estimated the pose of each camera independently from the measured 3D-to-2D correspondences. The implementation used OpenCV solvePnPRansac with an iterative PnP solution, 2,000 iterations, a confidence of 0.999, and a 10-pixel RANSAC reprojection threshold. Only RANSAC inliers were then used for a second iterative solvePnP refinement. From the refined rotation and translation, we calculated the camera center in the common corridor coordinate system. Calibration quality was quantified as the mean Euclidean reprojection error of the retained inlier correspondences.

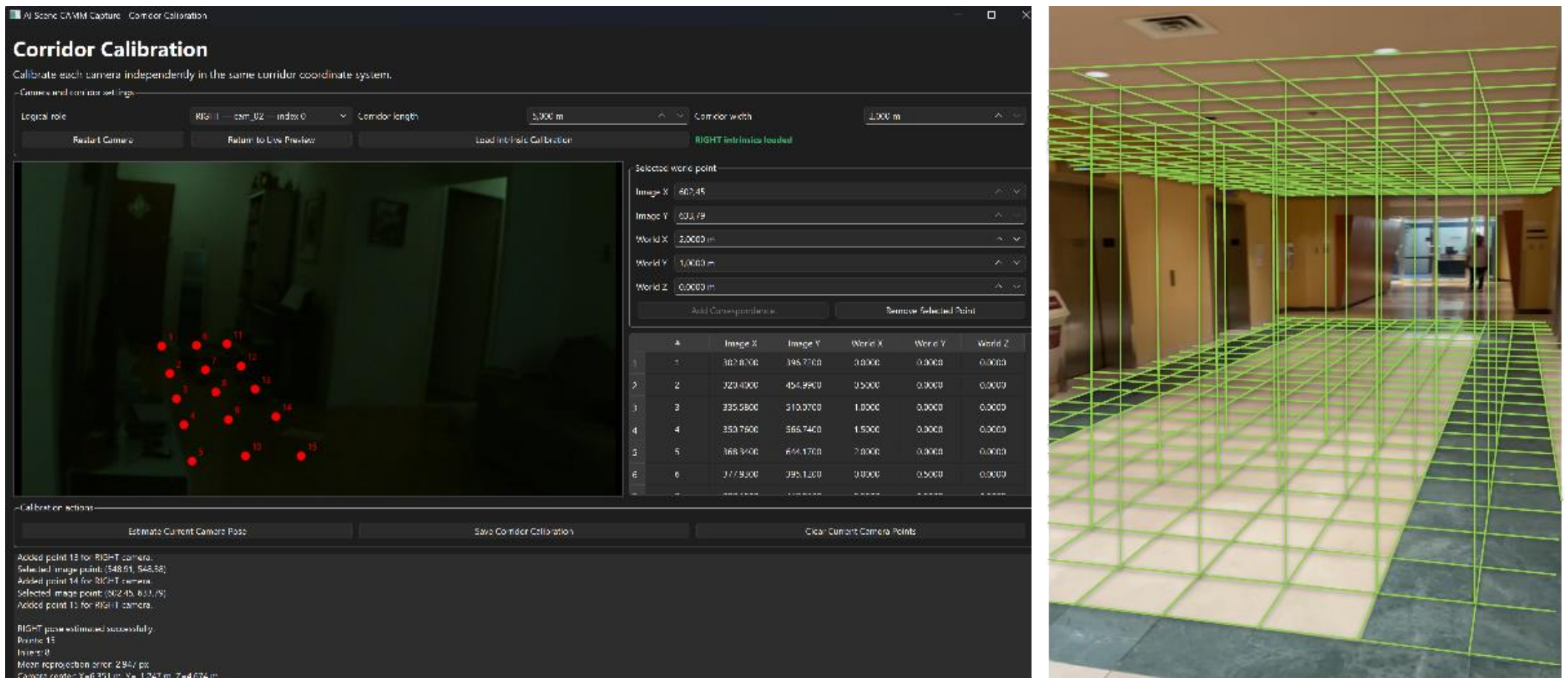

Figure 9A. Corridor-global extrinsic calibration procedure. Physical reference locations were associated with manually selected image points and their measured X, Y, and Z coordinates in metres.

We applied this procedure to the two camera configurations used for the level-walking and stair-locomotion experiments. For the level-walking configuration, 12 correspondences were provided for each camera and 9 were retained as RANSAC inliers. The mean inlier reprojection error was 1.862 px for cam_01 and 2.924 px for cam_02. The reconstructed camera centers produced an inter-camera baseline of 3.058 m. For the stair configuration, all 9 of 9 correspondences were retained for both cameras. The corresponding mean reprojection errors were 1.648 px and 2.315 px, with an inter-camera baseline of 1.632 m. Thus, the same metric calibration procedure was successfully applied after repositioning the cameras for two different locomotor recordings.

| Configuration | Points | Inliers | cam_01 error (px) | cam_02 error (px) | Baseline (m) |
| --- | --- | --- | --- | --- | --- |
| Level walking | 12 | 9 | 1.862 | 2.924 | 3.058 |
| Stair descent | 9 | 9 | 1.648 | 2.315 | 1.632 |

*Table 11. Corridor-global calibration results for the two experimental camera configurations.*

After estimating the full camera pose, we derived a separate homography for the corridor floor plane ($Z = 0$). This floor homography was used to map image locations to longitudinal and lateral floor coordinates. The $Z = 0$ definition applies only to this derived planar mapping; the preceding extrinsic pose estimation used the complete $X$, $Y$, and $Z$ reference coordinates. The saved corridor calibration contained the intrinsic parameters, rotation and translation, camera center, inlier and point counts, reprojection error, and forward and inverse floor homographies.

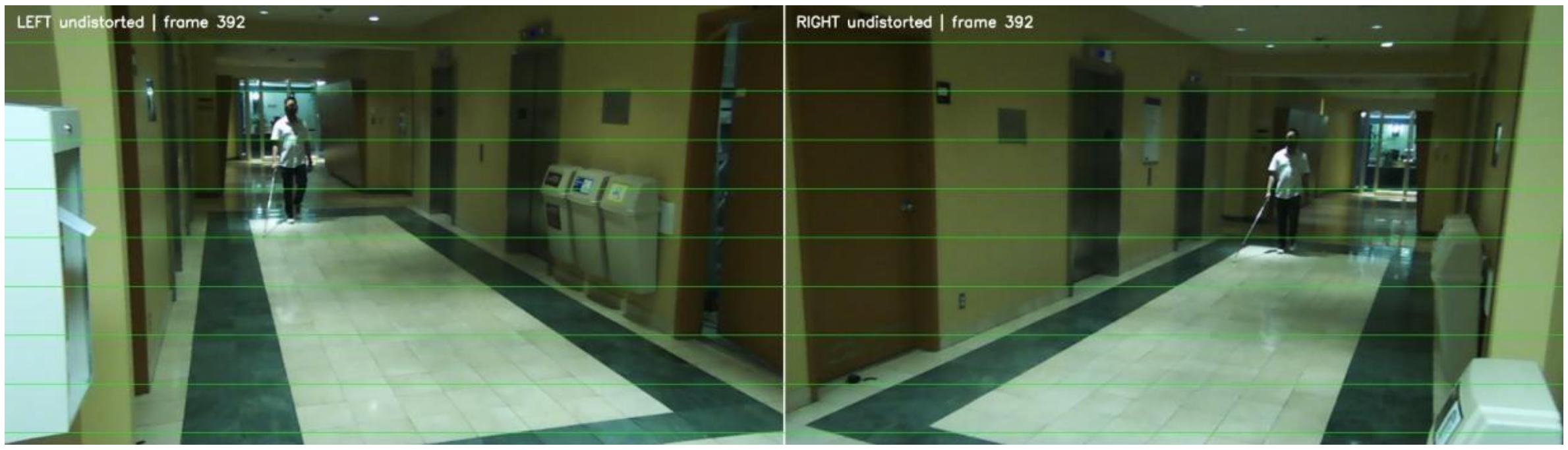

Figure 9B. Representative corrected dual-camera frame from the level-walking configuration used with the corridor-global calibration. The horizontal overlays were used as a visual quality-control aid and are not an independent measure of geometric accuracy.

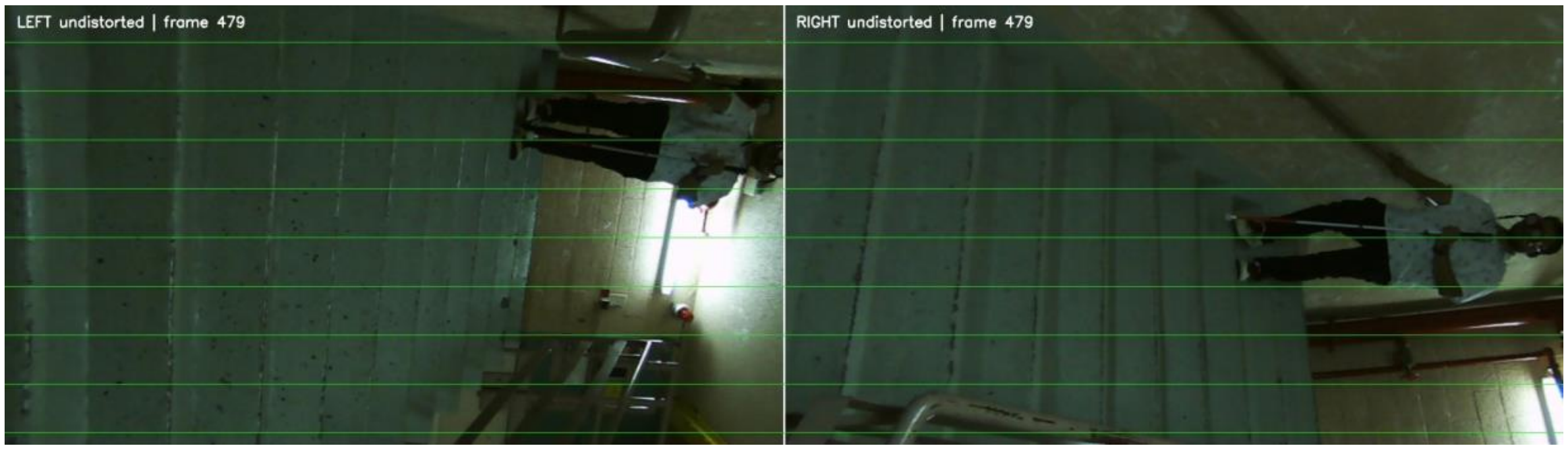

Figure 9C. Representative corrected dual-camera frame from the stair-locomotion configuration. The stair recording used a separate corridor-global camera pose corresponding to the repositioned cameras.

The metric calibration was subsequently used to express the reconstructed human trajectories in corridor coordinates. In the level-walking trial, the reconstructed pelvis advanced 11.20 m along the principal progression direction and followed a 3D path of 11.60 m. In the stair trial, the independently measured staircase contained 11 steps of 0.18 m, corresponding to a total vertical drop of 1.98 m. The reconstructed global pelvis drop was 1.434 m, giving an absolute difference of 0.546 m (27.56%). At the local stair level, the diagnostic plateau analysis produced a mean reconstructed step height of 0.171 m compared with the measured 0.180 m step height, a mean absolute difference of approximately 8.6 mm (4.76%). No scale correction was applied to force the reconstructed coordinates to the measured staircase dimensions.

These measurements show that the calibration produced a common metric reconstruction under two different camera geometries and provide both image-space calibration residuals and physical-scale checks of the reconstructed motion. However, we do not use the calibration correspondences themselves as an independent volumetric accuracy test because those points contributed directly to estimation of the camera poses. Likewise, the stair plateau analysis remains a diagnostic procedure rather than a validated gait-event detector. A separate held-out set of independently measured 3D reference locations would therefore be required to report volumetric reconstruction MAE or RMSE throughout the calibrated workspace.

## 11.4 Human Pose Reconstruction

We reconstructed human movement from the synchronized two-camera recordings using the calibrated multi-view geometry described above. For each camera, the pose-processing stage generated annotated video and frame-level COCO-17 keypoint coordinates, including the image location and confidence associated with each detected anatomical landmark ( see Figure 10). Corresponding two-dimensional detections from the left and right camera views were subsequently represented in the common calibrated coordinate system to generate frame-by-frame three-dimensional skeletal trajectories. This processing sequence provided a direct link between the original recordings, the detected anatomical landmarks, and the reconstructed motion used for the subsequent locomotor analyses.

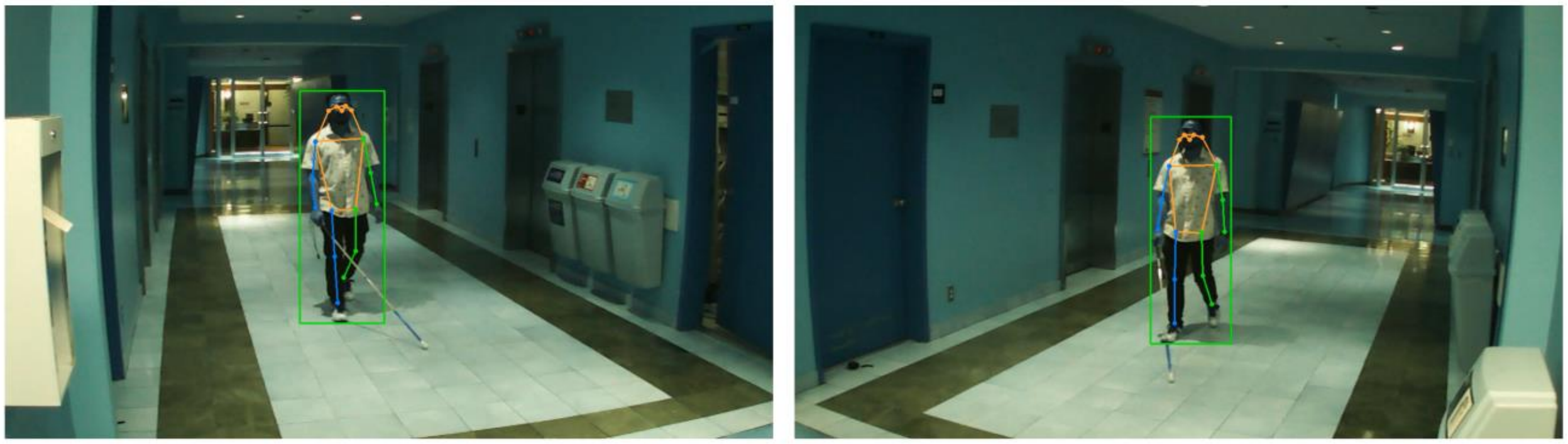

Figure 10. Human pose was reconstructed throughout the analyzed level-walking sequence.

The reconstructed skeleton preserved the spatial organization of the major body segments, including the shoulders, hips, knees, and ankles, while the participant progressed through the corridor. Because the reconstruction used the corridor-global calibration, the resulting trajectories were expressed in metres rather than in normalized image coordinates or arbitrary reconstruction units. This allowed the participant's displacement and the smaller lateral and vertical components of movement to be examined directly within the physical recording environment.

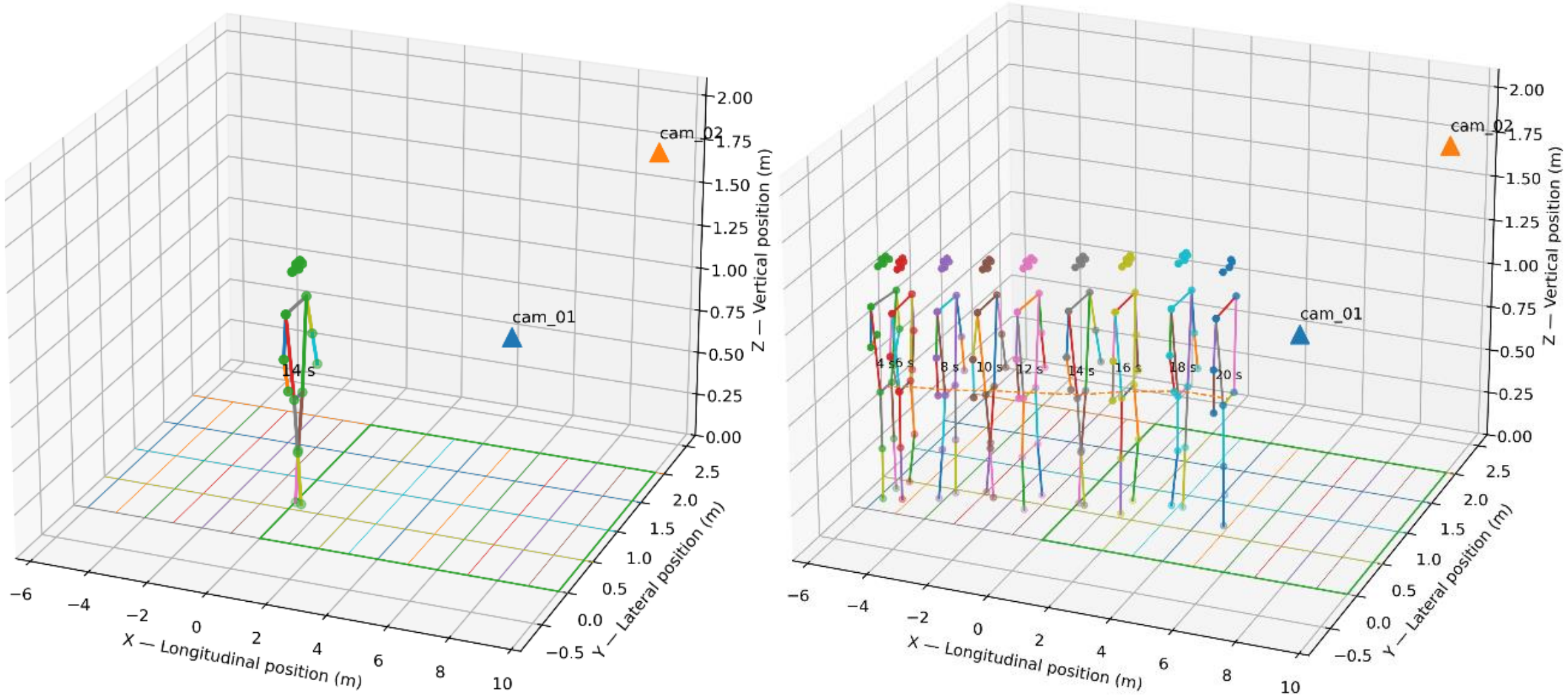

Figure 11. Three-dimensional human pose reconstruction during level walking. (A) Representative COCO-17 skeleton reconstructed at 14 s of the annotated video, showing the participant’s three-dimensional pose within the calibrated corridor reference frame. (B) Sequence of reconstructed skeletons sampled at 2-s intervals from 4 to 20 s.

For the level-walking session, the analyzed locomotor interval extended from 0.612 to 18.110 s, corresponding to 17.50 s of reconstructed walking. Over this interval, the pelvis trajectory showed a progression displacement of 11.20 m and a total three-dimensional path length of 11.60 m. The mean reconstructed walking speed was 0.663 m/s and the median speed was 0.753 m/s. The principal progression direction accounted for 99.99% of the trajectory variance, showing that the reconstructed movement was predominantly aligned with the expected direction of travel.

Movement orthogonal to the primary progression direction was substantially smaller. The lateral pelvis trajectory had a range of 0.186 m and a standard deviation of 0.033 m, whereas the vertical trajectory had a range of 0.098 m and a standard deviation of 0.015 m. Thus, the three-dimensional reconstruction retained the dominant forward displacement while also preserving the smaller lateral and vertical components of the participant's movement.

| **Measure** | **Result** |
| --- | --- |
| Analyzed walking interval | 17.50 s |
| Progression displacement | 11.20 m |
| 3D path length | 11.60 m |
| Mean walking speed | 0.663 m/s |

| **Measure** | **Result** |
| --- | --- |
| Median walking speed | 0.753 m/s |
| Progression variance fraction | 99.99% |
| Lateral range | 0.186 m |
| Lateral SD | 0.033 m |
| Vertical range | 0.098 m |
| Vertical SD | 0.015 m |

Table 12. Summary of the level-walking human pose reconstruction.

The reconstructed lower-limb trajectories also contained the alternating pattern expected during walking. A preliminary ankle-progression analysis identified 30 candidate step events, including 16 on the left side and 14 on the right side. These candidate events corresponded to a mean step time of 0.587 s and a preliminary cadence estimate of 102.9 steps/min. We report these values as outputs derived from the reconstructed trajectories rather than as validated gait-event measurements, because the automatic event-detection procedure has not yet been compared with an independent temporal reference.

Taken together, these results demonstrate end-to-end human pose reconstruction from the synchronized camera recordings to metric three-dimensional skeletal trajectories. The reconstructed data were sufficiently continuous to quantify whole-body progression, walking speed, lateral and vertical displacement, and preliminary bilateral stepping patterns. Specific gait-event and joint-level measures derived from these trajectories are considered separately from the demonstration of successful human pose reconstruction.

## 11.5 Gait Measurement

We used the reconstructed three-dimensional trajectories to obtain preliminary spatiotemporal gait measures during level walking. The analyzed walking interval lasted 17.50 s and covered a reconstructed path length of 11.60 m, with a progression displacement of 11.20 m. Mean walking speed was 0.663 m/s, with a median instantaneous speed of 0.753 m/s. The reconstructed trajectory was predominantly aligned with the direction of progression (Figure 12), which accounted for 99.99% of the trajectory variance. Lateral displacement remained limited, with a range of 0.186 m and a standard deviation of 0.033 m.

We also applied a preliminary ankle-progression approach to identify candidate gait events from the reconstructed lower-limb trajectories. The algorithm identified 30 candidate steps, including 16 left-side and 14 right-side events. The mean interval between candidate step events was 0.587 s, corresponding to an estimated cadence of 102.9 steps/min. These values demonstrate that temporal gait variables can be derived directly from the reconstructed 3D landmarks.

| **Gait measure** | **Result** |
| --- | --- |
| Analyzed walking duration | 17.50 s |
| Progression displacement | 11.20 m |
| 3D path length | 11.60 m |
| Mean walking speed | 0.663 m/s |
| Median walking speed | 0.753 m/s |
| Candidate step events | 30 |
| Left / right candidate events | 16 / 14 |
| Mean candidate step interval | 0.587 s |
| Estimated cadence | 102.9 steps/min |
| Lateral displacement range | 0.186 m |
| Lateral-position SD | 0.033 m |

Table 13. Preliminary spatiotemporal gait measures obtained from the reconstructed level-walking sequence.

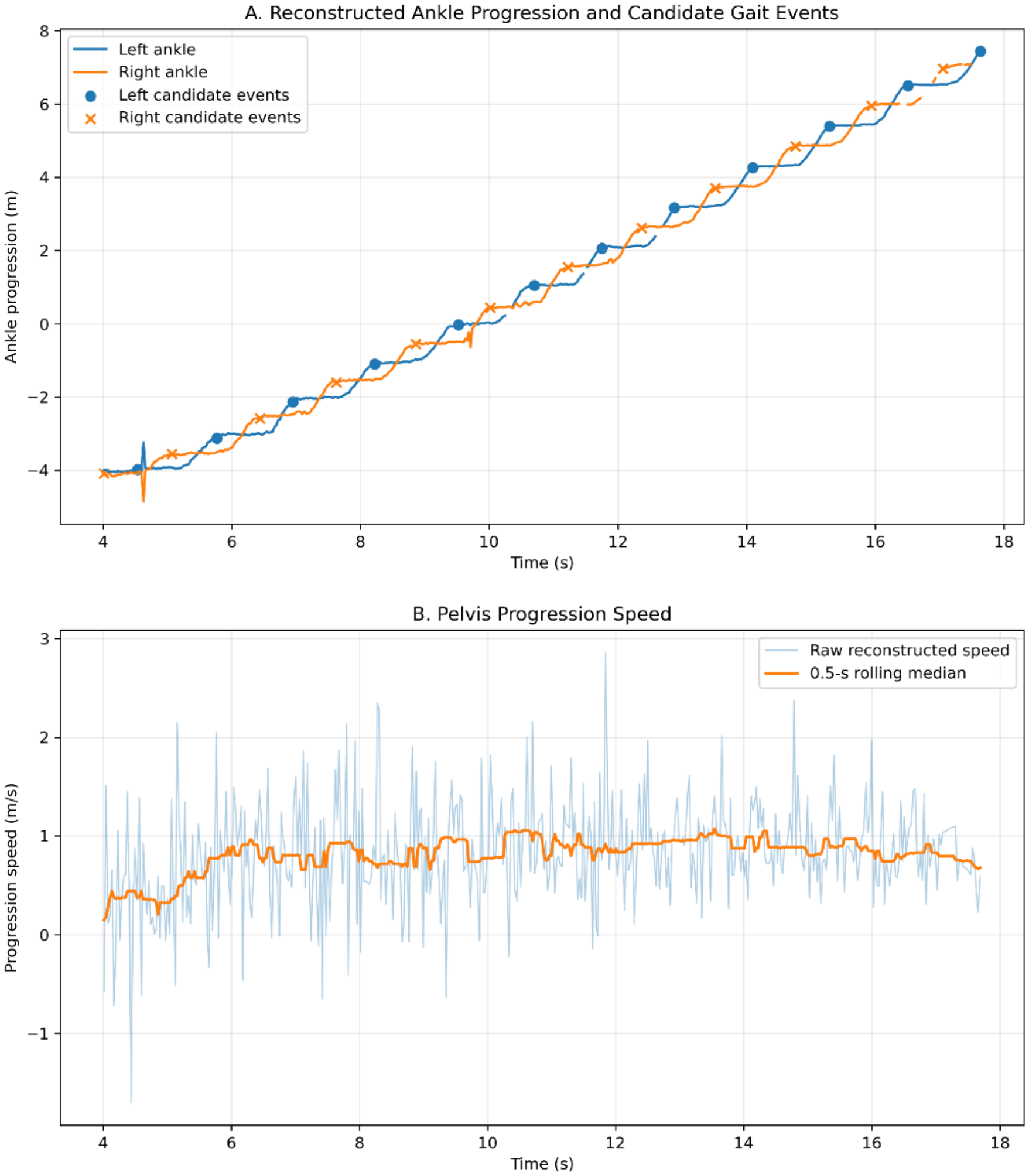

Figure 12 illustrates the temporal information extracted from the reconstructed movement sequence. The left- and right-ankle trajectories were used to identify candidate gait events, while the pelvis trajectory was used to estimate progression speed.

## 12. Discussion

We treated markerless gait analysis as a sequence of linked measurements rather than as a single pose-estimation output. This distinction was important because a visually plausible skeleton can still contain calibration, timing, or triangulation errors that influence the final gait variables. By retaining the intermediate outputs, we could examine calibration, temporal correspondence, 2D keypoint detection, and triangulation separately before interpreting the reconstructed movement.

The calibration results showed sub-pixel intrinsic reprojection errors, while the corridor-global calibration provided a common metric coordinate system for two different camera configurations. The level-walking reconstruction preserved a predominantly longitudinal trajectory, with 99.99% of pelvis-trajectory variance explained by the progression direction. The stair trial provided a more demanding geometric condition because forward and vertical movement occurred simultaneously and the cameras were repositioned for the staircase.

The stair comparison also illustrates why the different validation levels should remain separate. The reconstructed global vertical drop underestimated the measured staircase height by 0.546 m, whereas the local ankle-height transitions were substantially closer to the known 0.18-m step height. These observations indicate that locally plausible movement structure does not by itself establish global volumetric accuracy. The same distinction applies to the preliminary gait-event results: the alternating ankle trajectories produced physiologically plausible temporal structure, but the events were not independently annotated and are therefore not presented as validated heel-strike or toe-off measurements.

The principal contribution of the present work is therefore the reproducible integration of synchronized acquisition, camera calibration, metric multi-view reconstruction, and gait-oriented analysis while preserving the intermediate measurements required to identify where error enters the processing chain. The framework therefore emphasizes system integration and measurement traceability: raw recordings, timing information, calibration products, keypoint confidence, triangulation residuals, reconstructed trajectories, and derived gait outputs remain linked rather than being reduced to a final skeleton or gait value.

This positioning is distinct from dedicated multi-camera calibration software, whose primary objective is to estimate camera and target parameters as accurately and transparently as possible. For example, recent open-source tools support arbitrary numbers of cameras and calibration objects, joint intrinsic/extrinsic bundle adjustment, multiple camera models, and diagnostics such as parameter covariance, projection uncertainty, spatial residual maps, coverage analysis, and cross-validated error [17]. Those capabilities can strengthen the calibration stage of a future version of the present framework, but they do not replace the downstream problems addressed here: temporal correspondence, anatomical keypoint reconstruction, propagation of geometric quality information, and extraction of locomotor measurements

The present results support the use of the system as a technical platform for markerless three-dimensional locomotion analysis.

## 13. Limitations

The present implementation uses two cameras and is therefore sensitive to simultaneous occlusion and unfavorable triangulation geometry [1,10,15].

Pose reconstruction accuracy depends on the two-dimensional landmark detections and may be influenced by illumination, clothing, movement velocity, body orientation, image resolution, and temporary occlusion. The two-camera recordings also used software timestamps rather than hardware triggering; consequently, the reported temporal offsets characterize software-level correspondence and not direct sensor-exposure synchronization.

The experiments were performed primarily in a structured indoor environment and used a limited set of development trials. The physical staircase provided an external scale reference, but independent held-out 3D reference points were not distributed throughout the complete capture volume. The study therefore does not provide an independent volumetric 3D RMSE, and the preliminary gait-event outputs were not compared with force plates, instrumented walkways, manual event annotations, or an established motion-capture reference.

The current calibration implementation also has narrower diagnostic scope than specialized multi-camera calibration packages. Intrinsic and extrinsic parameters are estimated through established OpenCV procedures and evaluated primarily with reprojection residuals and physical reconstruction checks; the present implementation does not yet perform a single global bundle adjustment over all camera and target poses, estimate parameter covariance, generate spatial uncertainty maps, or use held-out calibration observations for cross-validation [17]. These omissions do not affect the definition of the present end-to-end framework, but they limit how completely calibration uncertainty can be quantified and propagated to the reconstructed gait variables

## 14. Future Work

Future work can extend the same acquisition and calibration structure to additional synchronized camera views to improve viewpoint diversity and reduce occlusion. The calibration module can also be expanded from pairwise/staged estimation to joint multi-camera, multi-target bundle adjustment, including posterior parameter covariance and additional calibration quality-control measures [17,18]. A subsequent goal is to propagate these calibration uncertainties into three-dimensional landmark confidence and, ultimately, into uncertainty bounds for derived gait measurements.

The framework can also incorporate inertial measurements as complementary acceleration and angular-velocity signals [14].

Additional experiments can examine turning, outdoor walking, changes in walking speed, obstacle negotiation, and other locomotor conditions after the corresponding reference measurements are defined.

Independent biomechanical reference measurements would be required to quantify volumetric 3D accuracy and to establish validity and reliability for specific clinical gait outcomes.

## 15. Data and Code Availability

The software components used for synchronized acquisition, calibration, three-dimensional reconstruction, and gait analysis were organized as modular components linked to session-specific recordings and analysis outputs.

Source code and datasets generated and/or analyzed during the current study are not publicly available because the recordings contain identifiable participant images, but research materials may be available from the corresponding author on reasonable request and subject to applicable institutional requirements.

The session-level organization retains the acquisition settings, calibration products, timestamps, reconstruction outputs, and analysis results required to reproduce the processing sequence from the stored recordings.

## 16. Conclusion

We developed and tested a two-camera workflow that integrates synchronized video recording, intrinsic and corridor-global camera calibration, markerless 2D pose estimation, multi-view 3D reconstruction, temporal processing, and gait-oriented analysis within one traceable workflow. The framework is intentionally modular: established calibration and pose-estimation methods can be replaced or improved without changing the session-level organization of the acquisition and downstream analysis.

The system maintained timestamp correspondence within one nominal frame for all 784 analyzed frame pairs and produced metric three-dimensional human-pose trajectories during level walking and stair descent. Level walking yielded a continuous 11.60-m reconstructed path and preliminary spatiotemporal gait outputs, while the stair trial demonstrated simultaneous forward and vertical reconstruction and provided a physical-scale comparison against measured stair geometry.

By evaluating calibration, synchronization, geometric reconstruction, pose reconstruction, and gait-related outputs separately, , the framework preserves the evidence needed to identify the source and propagation of measurement error. The central contribution is therefore not a new camera-calibration algorithm or a new pose network, but a reproducible acquisition-to-analysis architecture that turns synchronized multi-view video into auditable metric locomotion measurements and provides a clear path for incorporating more advanced calibration, sensing, and validation methods.

## Ethics Approval

Ethics approval for this study was obtained from the Comité d’éthique à la recherche Clinique (CERC) of the Université de Montréal (2023-5070) on November 24, 2023.

## Funding

This work was supported by the Social Sciences and Humanities Research Council of Canada (SSHRC) Insight Development Grant (430-2025-01001).

## Acknowledgments

The authors thank Prof. Yingzi Xiong, Qingying Gao, Rui Jin and Prajjol Raj for their contributions to technical discussions and development activities associated with the AI Scene CAMM framework.

## References

[1] Uhlrich SD, Falisse A, Kidziński Ł, Muccini J, Ko M, Chaudhari AS, Hicks JL, Delp SL. OpenCap: Human movement dynamics from smartphone videos. PLoS Computational Biology. 2023;19(10). doi:10.1371/journal.pcbi.1011462.

[2] Kanko RM, Laende EK, Davis EM, Selbie WS, Deluzio KJ. Concurrent assessment of gait kinematics using marker-based and markerless motion capture. Journal of Biomechanics. 2021;127:110665. doi:10.1016/j.jbiomech.2021.110665.

[3] D'Souza S, Siebert T, Fohanno V. A comparison of lower body gait kinematics and kinetics between Theia3D markerless and marker-based models in healthy subjects and clinical patients. Scientific Reports. 2024;14:29154. doi:10.1038/s41598-024-80499-8.

[4] Wishaupt K, Schallig W, van Dorst MH, Buizer AI, et al. The applicability of markerless motion capture for clinical gait analysis in children with cerebral palsy. Scientific Reports. 2024;14:11910. doi:10.1038/s41598-024-62119-7.

[5] Wade L, Needham L, McGuigan P, Bilzon J. Applications and limitations of current markerless motion capture methods for clinical gait biomechanics. PeerJ. 2022.

[6] Varcin F, Boocock MG. The accuracy, validity and reliability of Theia3D markerless motion capture for studying the biomechanics of human movement: A systematic review. Artificial Intelligence in Medicine. 2026;173:103332.

[7] Cao Z, Simon T, Wei SE, Sheikh Y. Realtime Multi-Person 2D Pose Estimation using Part Affinity Fields. Proceedings of the IEEE Conference on Computer Vision and Pattern Recognition (CVPR). 2017.

[8] Mathis A, Mamidanna P, Cury KM, et al. DeepLabCut: markerless pose estimation of user-defined body parts with deep learning. Nature Neuroscience. 2018;21:1281–1289. doi:10.1038/s41593-018-0209-y.

[9] Pavllo D, Feichtenhofer C, Grangier D, Auli M. 3D Human Pose Estimation in Video With Temporal Convolutions and Semi-Supervised Training. Proceedings of the IEEE/CVF Conference on Computer Vision and Pattern Recognition. 2019:7753–7762.

[10] Karashchuk P, Rupp KL, Dickinson ES, et al. Anipose: A toolkit for robust markerless 3D pose estimation. Cell Reports. 2021;36.

[11] Kosourikhina V, Kavanagh D, Richardson MJ, Kaplan DM. Validation of deep learning-based markerless 3D pose estimation. PLoS ONE. 2022;17(10). doi:10.1371/journal.pone.0276258.

[12] Zhang Z. A Flexible New Technique for Camera Calibration. IEEE Transactions on Pattern Analysis and Machine Intelligence. 2000;22(11):1330–1334. doi:10.1109/34.888718.

[13] Garrido-Jurado S, Muñoz-Salinas R, Madrid-Cuevas FJ, Marín-Jiménez MJ. Automatic generation and detection of highly reliable fiducial markers under occlusion. Pattern Recognition. 2014;47(6):2280–2292.

[14] Yamamoto M, Shimatani K, Ishige Y, et al. Verification of gait analysis method fusing camera-based pose estimation and an IMU sensor in various gait conditions. Scientific Reports. 2022;12:17719. doi:10.1038/s41598-022-22246-5.

[15] Hartley RI, Sturm P. Triangulation. Computer Vision and Image Understanding. 1997;68(2):146–157. doi:10.1006/cviu.1997.0547.

[16] Kinfu KA, Vidal R. Transformers with Joint Tokens and Local-Global Attention for Efficient Human Pose Estimation. arXiv. 2025;arXiv:2503.00232.

[17] Schneider J, Förstner W. Bundle Adjustment and System Calibration with Points at Infinity for Omnidirectional Camera Systems. Photogrammetrie – Fernerkundung – Geoinformation. 2013;2013(4):309–321. doi:10.1127/1432-8364/2013/0179.

[18] Börlin N, Murtiyoso A, Grussenmeyer P. Efficient Computation of Posterior Covariance in Bundle Adjustment in DBAT for Projects with Large Number of Object Points. International Archives of the Photogrammetry, Remote Sensing and Spatial Information Sciences. 2020;XLIII-B2-2020:737–744. doi:10.5194/isprs-archives-XLIII-B2-2020-737-2020.